\documentclass[10pt,twocolumn,letterpaper]{article}

\usepackage[pagenumbers]{cvpr} %

\usepackage{cuted} %

\usepackage{currfile} %

\usepackage{caption} %

\usepackage{graphicx}
\usepackage{caption}
\usepackage{booktabs} %
\usepackage{amsmath}  %
\usepackage{amsfonts}
\usepackage{array}
\usepackage{tabularx}
\usepackage{adjustbox}
\usepackage{algorithm}
\usepackage{algpseudocode}

\makeatletter\renewcommand{\p@subtable}{\thetable.}\makeatother
\DeclareCaptionLabelFormat{tabdot}{\thetable.#2}
\definecolor{linkblue}{rgb}{0.21,0.49,0.74}
\usepackage[pagebackref,breaklinks,colorlinks,allcolors=linkblue]{hyperref}

\title{Can We Regress Periods from Differential Representations?\vspace{-0.5em}}

\author{Tejas Lohia$^{1,2,*}$ \quad Matthew Graham$^{2}$ \quad Pavlos Protopapas$^{3}$ \quad Ashish Mahabal$^{2,*}$\\[0.4em]
{\normalsize $^{1}$Indian Institute of Technology Gandhinagar \quad $^{2}$California Institute of Technology \quad $^{3}$Harvard University}
}

\def\maketitlesupplementary
   {
   \newpage
       \twocolumn[
        \centering
        \Large
        \textbf{Can We Regress Periods from Differential Representations?}\\
        \vspace{0.5em}Supplementary Material \\
        \vspace{1.5em}
        \vspace{1.0em}
       ] %
   }

\begin{document}
\maketitle
\begingroup\renewcommand\thefootnote{}\footnotetext{\raggedright $^{*}$Equal contribution and corresponding authors.\\\texttt{tejas.lohia@iitgn.ac.in} (T. Lohia)\\\texttt{aam@astro.caltech.edu} (A. Mahabal)}\endgroup

\begin{abstract}
Periodicity is a recurring structure in natural signals, motion, and video. Yet estimating a period is commonly formulated as a search over candidate values, with the resolution of the estimate determined by the candidate grid. We ask whether a period can instead be inferred directly from the structure of the observations. Our starting observation is that pairs of measurements separated by an integer multiple of the period tend to exhibit similar values. Collecting pairwise time differences and value differences into a two-dimensional dm-dt image makes this repetition visible as a sequence of bands. On a logarithmic time-gap axis, changing the period shifts the bands while preserving their arrangement, turning period estimation into a spatial pattern-recognition problem. We use a hybrid convolutional-transformer architecture to regress the period from this image. Since periods measured from real recordings inherit the errors of the methods used to obtain them, we train on synthetic signals with exact periods, constructed using the shapes, sampling patterns, and noise of real observations. The model outperforms existing methods on synthetic data. Across additional domains, the same representation and network count repeated actions in video, recover stellar periods, assess periodicity in tide-gauge records, and detect circadian rhythms in gene-expression data. Finally, attribution and deletion experiments on synthetic signals show that period prediction relies primarily on the spatial regions corresponding to the expected bands.
\end{abstract}

\section{Introduction}

Recovering the period at which a signal repeats is a fundamental step in time series analysis. It supports forecasting, anomaly detection, and the study of physical and industrial processes \citep{wu2023timesnet,wen2021robustperiod}. Real recordings make the task hard. Observations are noisy, unevenly spaced, and interrupted by gaps, and only a few cycles may fit inside one recording.

The standard answer is a search. A set of candidate periods is proposed, the series is scored against each one, and the best candidate is returned. The score is either spectral power in the frequency domain \citep{lomb1976,scargle1982,vanderplas2018} or the tightness of the folded curve in the time domain \citep{stellingwerf1978,schwarzenberg1989,kovacs2002}. Both families share one limit. The observations determine which candidate wins, while the candidates themselves come from the search, so the answer depends on the candidate list. Each family also has a known failure. Spectral power can lock onto the sampling pattern, and folding can confuse the period with an integer multiple of it.

Learning-based methods have improved this setting, but mostly inside the same frame. Some give the network a richer view of the series \citep{naul2018,donoso2023,monsalves2024,zhang2021}, and some replace the score with a new statistic \citep{estevez2010} or add a learned classifier that selects among periodogram candidates \citep{xu2022}. Most of the closest work regresses the period directly but feeds the network a wavelet or periodogram transform whose axes are the candidate frequencies a search would scan \citep{claytor2022,schochet2026}, and the rest works on the regularly gridded or differenced curve \citep{blancato2022,kamai2025lightpred}. This leaves an open question. Can the period be regressed directly from a representation that is formed without scoring any trial period?

In this work we show that it can. The key observation is that a repeating signal leaves a clear trace in the differences between pairs of observations. Two observations separated by a whole number of periods fall at the same phase and look alike, while observations at other separations generally do not. Collecting all pairwise differences in time and value into a dm-dt image \citep{mahabal2017} turns this trace into bands whose spacing is the period. Every pair contributes, so evidence is pooled over the whole recording, and the image does not depend on the time origin or on the absolute level of the series. A hybrid convolutional-transformer network reads the band spacing: a convolutional stem detects the bands, and a transformer relates their positions along the lag axis and outputs a distribution over log period. A short second stage then decides the harmonic and sharpens the estimate. This stage is a statistical procedure with no learned parameters. The period is regressed from a pairwise representation, and no stage folds the data at, or scores the data against, a set of trial periods. The image has binned axes and the output head has bins, but none of these is a period hypothesis tested against the data. The dm-dt image was proposed for classification \citep{mahabal2017}, and we show in this paper that it also supports direct period regression.

Labels are the second difficulty. For real recordings, the only available periods come from search methods, so a model trained on them would inherit their errors, and an evaluation against them would reward reproducing the search. On the primary testbed, the model is therefore trained only on synthetic series with exact periods, built from the shapes, sampling times, and noise of real recordings. On real recordings the reference periods are the highest periodogram peak of each recording, so agreement with them measures consistency with a periodogram and is never called accuracy. The main real measure is fold quality. It asks whether the model's period lies on the reference's harmonic and folds the recording more tightly than the reference period.

The primary setting uses a synthetic corpus \citep{dataset2026} of series with exact periods, built from the shapes, sampling times, and noise of real recordings from a public time-domain survey \citep{ricker2015}. Evaluation uses its held-out synthetic split and 68,990 real recordings from the same survey. The four findings below concern this primary setting.

We find four things. First, on the primary synthetic test set, the model clearly beats a periodogram and three published learned methods retrained on the same data. Second, on real recordings, the model’s period folds tighter than the reference for $59.7\%$ of recordings that the reference folds. It also agrees with the reference period for $61\%$ of recordings; these reference periods come from a periodogram search and need not be correct, which is why a periodogram agrees with them more often. Third, the bands sit at known lags, the multiples of the period, so we can test where the network looks; on synthetic series, attribution and deletion both point to the bands. Fourth, controls show that the predictions come from recurrence. Fourth, controls show that the predictions come from recurrence: shuffling the time order of a series drops accuracy to near zero.

Beyond the primary setting, we evaluate the same representation and network across video, physical recordings, and biological rhythms. For video, trained only on RepCount \citep{hu2022transrac} and evaluated without fine-tuning, our model beats every published exemplar-free counter trained on RepCount on QUVA \citep{runia2018quva} and has the best off-by-one accuracy among them on UCFRep \citep{zhang2020ucfrep}. On held-out tide-gauge stations \citep{caldwell2015}, whose periods are fixed by lunar and solar orbits, it folds records tighter than a periodogram. On the TimeTrial circadian benchmark \citep{nesscohn2020}, it detects cycling better than four standard tests. On a second survey, Kepler \citep{borucki2010}, after fine-tuning on catalogue periods \citep{mcquillan2014,kirk2016}, it recovers the catalogue period with a tighter fold than the catalogue for $85\%$ of the stars the catalogue folds, compared with $69\%$ for a periodogram.

\section{Related Work}

\vspace{1mm} \textbf{Search-based and learning-based period estimation.} Classical estimators evaluate a grid of trial periods, ranking candidates by spectral power \citep{lomb1976,scargle1982,vanderplas2018} or by the tightness of the folded series \citep{stellingwerf1978,schwarzenberg1989,kovacs2002}. Although their scoring criteria differ, both rely on a fixed candidate set \citep{graham2013b,graham2013a}. Learning-based methods have largely remained within this framework. Encoders for irregular series primarily target classification or general representation learning \citep{naul2018,donoso2023,monsalves2024,zhang2021}, while period-specific methods replace the scoring function with a new statistic \citep{estevez2010} or learn a classifier over periodogram candidates \citep{xu2022}. In the latter case, candidate periods must still be enumerated upstream.

\vspace{1mm} \textbf{Direct period regression.} The closest methods regress periods with neural networks without ranking trial candidates at inference. Claytor et al.\ and Schochet et al.\ use wavelet power spectra or segmented Lomb–Scargle periodograms, whose axes still represent trial frequencies \citep{claytor2022,schochet2026}. Blancato et al.\ use regularly sampled light curves \citep{blancato2022}, LightPred uses a differenced curve and its autocorrelation, which is one-dimensional and requires uniform sampling \citep{kamai2025lightpred}, and other methods rely on hand-crafted features \citep{gomes2024xgboost}. We share this regression setting and do not claim to introduce it. Instead, we use the dm-dt image \citep{mahabal2017}, originally proposed for classification. Unlike the structure function, which summarizes value differences at each lag \citep{simonetti1985}, it retains their full distribution. To our knowledge, this representation has not previously been used for period recovery.

\vspace{1mm} \textbf{Images of series, and periodicity in vision.} Recurrence plots \citep{eckmann1987} and Gramian angular fields \citep{wang2015gaf} turn uniformly sampled series into 2D images of pairs of time points, indexed by absolute time. ViTST draws irregular series as line plots for a vision transformer \citep{li2023vitst}. RepNet and TransRAC count repeated actions from the self-similarity of video frames, which needs frames at a regular rate \citep{dwibedi2020repnet,hu2022transrac}. The dm-dt image is also built from pairs, but indexes them by time difference. So it ignores the time origin, handles irregular sampling by construction, and the period is its band spacing.

\vspace{1mm} \textbf{Interpreting vision models.} Integrated gradients \citep{sundararajan2017} show which parts of the input a prediction depends on. Sanity checks with random weights \citep{adebayo2018} ask whether such maps reflect what the model uses. We use these tools with one advantage: the band positions are known from the period, so every map can be scored against them.
\section{The dm-dt Representation for Period Regression}
\label{sec:dmdt}

Periodicity has a simple signature in the space of pairwise differences. If a signal repeats with period $P$, two observations separated in time by a multiple of $P$ fall at the same phase and so differ little in value. Separations away from a multiple generally span different phases and tend to give larger differences. As the time separation grows, the spread of differences therefore contracts at $\Delta t \approx P, 2P, 3P, \ldots$. This gives a recurring pattern whose spacing along the time-separation axis is the period.

\begin{figure}[!t]
\includegraphics[width=\columnwidth]{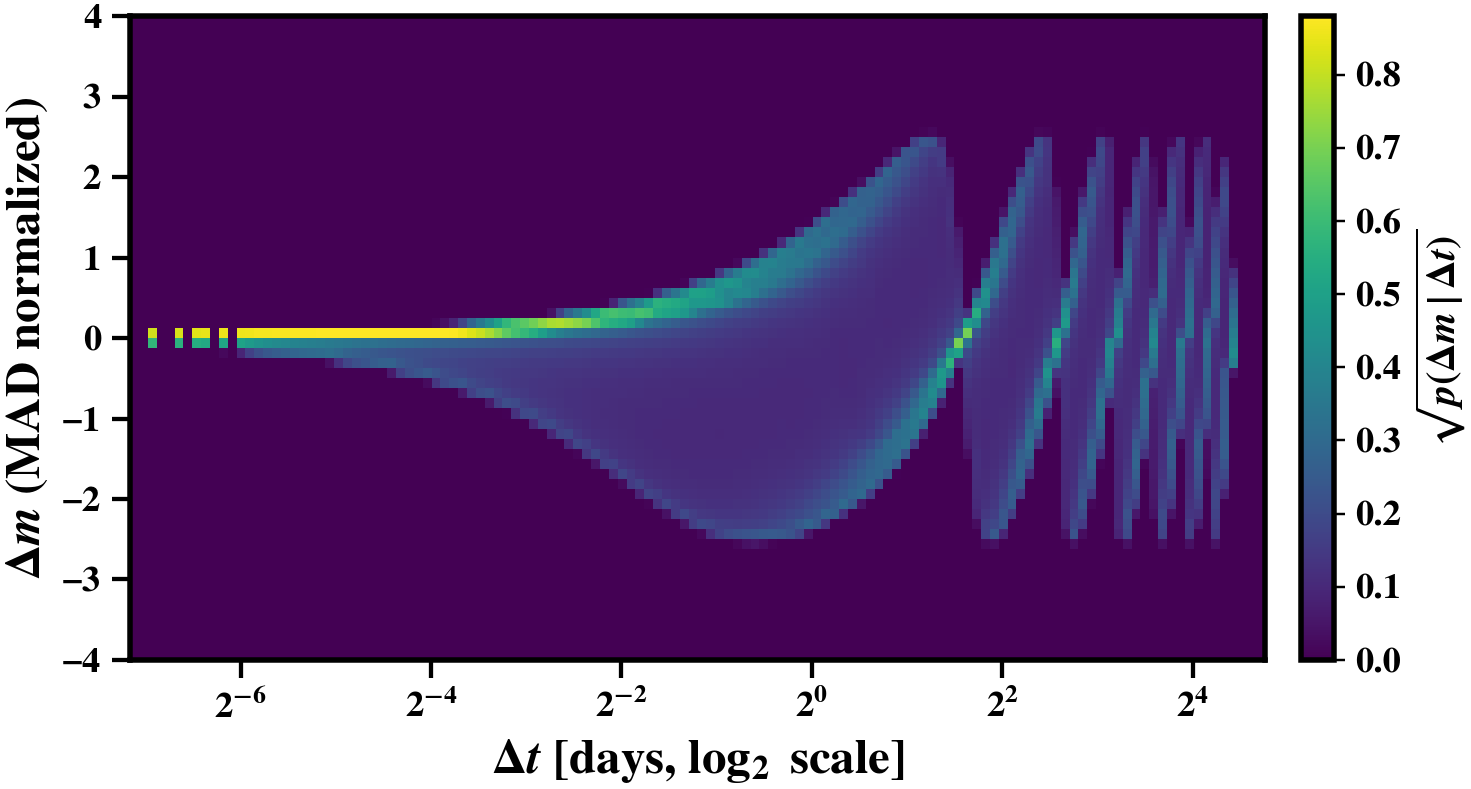}\vspace{-1.0em}
\captionof{figure}{Example dm-dt image of a Cepheid with MAD-normalized $\Delta m$. The spread of $\Delta m$ contracts at lags near multiples of the period, which gives bands along the logarithmic lag axis.}
\vspace{-1.2em}
\label{fig:dmdt-cepheid-example}
\end{figure}

The dm-dt image makes this pattern visible. Every pair of observations is placed in a two-dimensional histogram over time difference and value difference (Fig.~\ref{fig:dmdt-cepheid-example}), so a periodic series appears as a texture of bands whose spacing encodes the period. The network reads the period from the geometry of the image, without searching a grid of trial periods.

The lag axis is logarithmic. The bands sit at
\begin{equation}
    \log \Delta t_k = \log k + \log P,
    \qquad k = 1, 2, 3, \ldots
\end{equation}
A new period only changes the $\log P$ term. The whole band pattern shifts along the axis while preserving its shape. Finding the period therefore amounts to locating a known texture. 

The dm-dt representation has three properties that address the challenges of irregular sampling. It depends only on time differences, making it invariant to the time origin. Values are normalized per series, making it invariant to offset and scale. Pairs separated by integer multiples of $P$ contribute to the same bands, pooling evidence across the recording despite irregular sampling and gaps.

Each series is mapped to a fixed-size image as follows. Values are first standardized robustly, by subtracting the median and dividing by the scaled median absolute deviation \citep{rousseeuw1993}. Every ordered pair $i<j$ then gives a time separation $\Delta t_{ij}=t_j-t_i$ and a normalized difference $\Delta m_{ij}=\tilde m_j-\tilde m_i$. These pairs are accumulated on a $64\times128$ grid, with $\Delta t\in[0.007,27]$\,d in logarithmic bins and $\Delta m\in[-4,4]$ in linear bins. The bin counts are
\begin{equation}
n_{ab}=\sum_{i<j}\mathbb{1}\!\left[(\Delta t_{ij},\Delta m_{ij})\mapsto b_{ab}\right],
\end{equation}
where pairs with $\Delta t\leq0$ or $\Delta t\geq27$\,d are discarded. Separations below the first bin edge map to the first time bin, and out-of-range $\Delta m$ values map to the nearest edge bin. The histogram is normalized to unit total mass, $D_{ab}=n_{ab}/\sum_{a',b'}n_{a'b'}$. The logarithmic $\Delta t$ axis starts at about ten minutes, where shorter separations are pooled into the first bin, and ends at the full recording length (Appendix~B).
\section{Dataset}
\label{sec:dataset}

Real recordings carry no exact period labels, so the model is trained on the synthetic corpus of \citet{dataset2026}. Every series in this corpus is assembled from real shapes, sampling times, and noise, and its period is drawn independently, so the label is exact and no search method is involved. The corpus is regenerated here with two changes to the generator (Appendix~C).

\vspace{1mm} \textbf{Source recordings.} The real recordings come from a public time-domain survey \citep{ricker2015}, with a reference period and a class label for each series from a published catalogue \citep{gao2025}. After processing, $69{,}295$ recordings remain, covering ten classes of signal shape. These reference periods are the highest periodogram peaks for each recording, refined within $1\%$ \citep{gao2025}, so they are the search results. They are never used as training targets.

\vspace{1mm} \textbf{Synthetic series.} Each synthetic series combines three parts that are taken from real recordings and stripped of their labels. A template gives the shape of one cycle, with its period divided out. A sampling window gives the observation times, gaps, and noise level. The period is drawn independently from a per-class distribution, and the amplitude follows a per-class relation to the period. Slow amplitude modulation, correlated noise, and small phase drift are added, and extra modes are added for the multi-mode classes. The dataset holds $15{,}000$ series for each of the ten classes, split by template so that no shape appears in more than one split.

Further details about the corpus and its difficulty are in Appendix~C.

\begin{figure*}[t]
\centering
\includegraphics[width=0.9\textwidth]{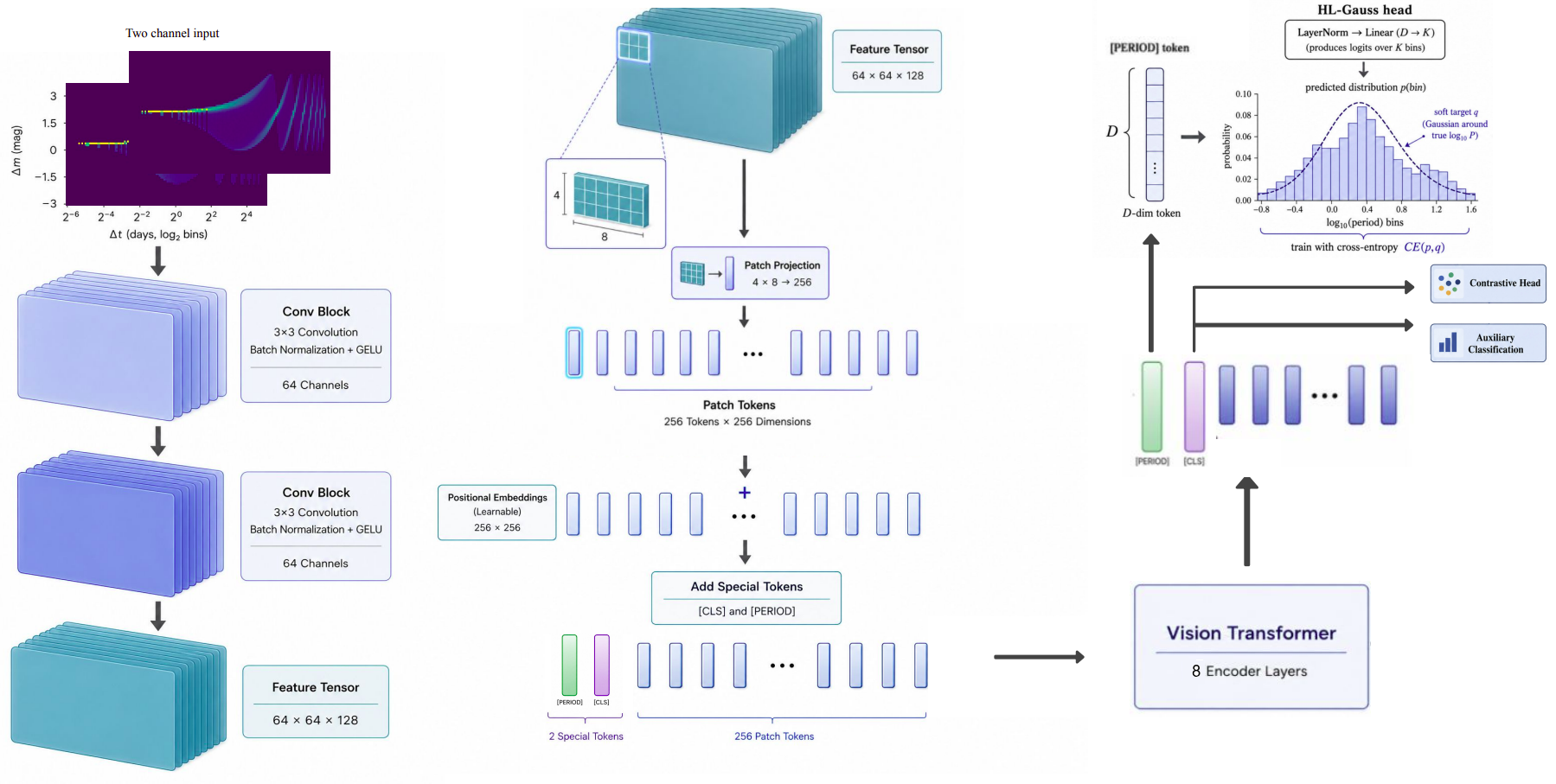}\vspace{-1.0em}
\caption{Architecture overview. The dm-dt image is encoded by a convolutional stem and a transformer. The \texttt{[PERIOD]} token is decoded by a distributional head over log-period bins, while \texttt{[CLS]} carries auxiliary losses used only in training.}\label{fig:architecture}
\end{figure*}

\section{Model}
\label{sec:model}

\subsection{Overview}

In the dm-dt image, the period appears as recurring structure spread over the whole image, because pairs separated by any multiple of the period all contribute. A regressor therefore has to combine evidence from the entire image. The method has two stages. The first is a network with four parts (Fig.~\ref{fig:architecture}). A small convolutional stem extracts local features, which are cut into patches that become tokens. A transformer encoder lets a dedicated period token gather evidence from all tokens, and a distributional head turns its state into a probability over log-period bins. The components are standard, and the choices that fit the image are the positional encoding on the lag axis and the distributional output. The second stage (Section~\ref{sec:refine}) is a statistical refinement of the estimate with no learned parameters.

\subsection{Input Channels}

The network takes two channels, $X=[H^{0},H^{1}]\in\mathbb{R}^{2\times64\times128}$. The first, $H^{0}=D$, is the dm-dt image of Section~\ref{sec:dmdt}. The second, $H^{1}$, weights each pair by how strongly the series oscillates, at the time of that pair, at a period equal to the lag of the pair. One Morlet wavelet transform \citep{torrence1998} of the resampled series gives the power $w(s,t)$ at $64$ scales whose equivalent periods are log-spaced over the lag range. Each pair takes the scale $s(\Delta t_{ij})$ closest to its lag and averages the power at its two times, $w_{ij}=\tfrac12\big[w(s(\Delta t_{ij}),t_i)+w(s(\Delta t_{ij}),t_j)\big]$. Each cell stores the count-corrected mean weight,
\begin{equation}
H^{1}_{ab}=\frac{(\bar H_{ab})^{\gamma}}{\sum_{a',b'}(\bar H_{a'b'})^{\gamma}},
\qquad
\bar H_{ab}=\frac{1}{n_{ab}+1}\sum_{(i,j)\in b_{ab}}w_{ij},
\end{equation}
with $\gamma=0.5175$. A mean is used and not a sum, because the number of pairs per lag bin grows steeply with lag. The scales are a fixed filter bank that is evaluated once per series, and no scale is ranked, selected, or scored as a period. Every result also holds for the density-only ablation, which has no wavelet channel.

\subsection{Convolutional Stem and Tokens}

Each channel is batch normalized. The period shows up as local regularities, namely the contraction of differences and the banding at certain lags, so a shallow stem of two $3\times3$ convolutions ($2\!\rightarrow\!64\!\rightarrow\!64$ channels) first builds a local feature map $F\in\mathbb{R}^{C\times H\times W}$ with $C=64$, and the first convolution also fuses the two channels. This follows hybrid vision transformer designs \citep{dosovitskiy2021,cvt,earlyconv}. The map is cut into non-overlapping $4\times8$ patches, and each patch is projected linearly to a token of dimension $256$, which gives $N=(H/4)(W/8)=16\times16=256$ tokens.

\subsection{Positional Encoding}

The two axes of the dm-dt image are not interchangeable, so a single learned 2D positional embedding would fail to capture their distinct roles. The difference axis $\Delta m$ is ordered but unitless. The lag axis $\Delta t$ is physical and logarithmic, and it is the axis along which the period recurs, at $\Delta t \approx P, 2P, 3P, \dots$. The two axes are therefore encoded separately and summed,\vspace{-0.25em}
\begin{equation}
E^{\mathrm{pos}}_{ij}=E^{\Delta m}_{i}+E^{\Delta t}_{j}.
\end{equation}

Let $\omega_k=10000^{-2k/d}$. The difference embedding is the standard sinusoidal encoding of the patch index $i$, while the lag embedding is evaluated at the lag $\bar{\tau}_j$ at the center of patch $j$,
\begin{equation}
\begin{aligned}
E^{\Delta m}_{i,2k}&=\sin(i\omega_k),&
E^{\Delta m}_{i,2k+1}&=\cos(i\omega_k),\\
E^{\Delta t}_{j,2k}&=\sin(\log_{10}\bar{\tau}_j\,\omega_k),&
E^{\Delta t}_{j,2k+1}&=\cos(\log_{10}\bar{\tau}_j\,\omega_k).
\end{aligned}
\end{equation}

Using $\log_{10}\bar{\tau}_j$ turns multiplicative changes in lag into approximately translational shifts along the encoded axis. Lags related by a harmonic factor then keep a consistent relative geometry at every period scale. The embeddings stay fully trainable, and the sinusoidal form only sets their initial values.

\subsection{Period Token and Encoder}

Two learnable tokens are prepended to the $N=256$ patch tokens. These are a period token $\mathrm{[PERIOD]}$ and a class token $\mathrm{[CLS]}$, each with its own learned positional embedding. Through global self-attention, the period token gathers the evidence that is spread across the image. The class token carries auxiliary losses that are used only in training. The two tokens share self-attention, so the auxiliary gradients also shape the features that the period token uses. The sequence is processed by eight pre-norm transformer blocks with eight attention heads each, and the model has about seven million parameters (Appendix~D).

\subsection{Distributional Period Prediction}
\label{sec:hlgauss}

The head decodes the final state of the period token as a distribution over log-period bins and not as a single number. A scalar head returns one point, and when the evidence supports several periods, such as the harmonically related $P$, $P/2$, and $2P$, that point is pushed toward a value between them that matches none. A distribution places mass on each candidate and lets their relative weights decide the estimate, so the ambiguity stays visible.

The distribution is a categorical over $K=224$ uniform bins in $\log_{10}P\in[-2.155,\,1.473]$, about $0.007$ to $29.7$ days. Uniform bins in log period match the logarithmic lag axis of the input. Training follows the HL-Gauss histogram loss \citep{imani2018,farebrother2024}. The true $\log_{10}P$ is encoded as a Gaussian soft target of width $2.39$ bins, and the head is trained with cross-entropy against it, so a prediction one bin away is penalized less than one several bins away.

The estimate is the expectation over bin centers, $\log_{10}\hat{P}=\sum_{k}p_{k}c_{k}$, which is the decoder used in training and model selection. When the distribution has two peaks, for example at $P$ and $2P$, this expectation falls between them. Local-mode decoding takes the same expectation over only the bins within eight of the highest peak, and it is reported as a control.
The width of the distribution also serves as an uncertainty signal, which is examined in Section~\ref{sec:experiments}.

\subsection{Training Objectives}
\label{sec:training}

The main loss is the HL-Gauss cross-entropy on $\mathrm{[PERIOD]}$. Two auxiliary losses act on $\mathrm{[CLS]}$ and are discarded before inference. The first is a classification loss on the signal class, with label smoothing \citep{szegedy2016}. The second is a supervised contrastive loss \citep{khosla2020}. Both give the backbone an early signal to organize its morphological features. The period head is never given the class label, and the controls in Section~\ref{sec:experiments} show that the period estimate does not rely on the class. The total objective is a weighted sum,
\begin{equation}
\begin{aligned}
\mathcal{L}
&=
\lambda_{\mathrm{period}}\,
\mathcal{L}_{\mathrm{HLGauss}}(\mathrm{[PERIOD]})
\\
&\quad
+\,
\lambda_{\mathrm{con}}\,
\mathcal{L}_{\mathrm{SupCon}}(\mathrm{[CLS]})
+\,
\lambda_{\mathrm{cls}}\,
\mathcal{L}_{\mathrm{class}}(\mathrm{[CLS]}),
\end{aligned}
\end{equation}
with $\lambda_{\mathrm{period}} = 1.0$, $\lambda_{\mathrm{con}} = 0.117$, and $\lambda_{\mathrm{cls}} = 0.215$, selected, together with every other training and architecture hyperparameter, by an Optuna search \citep{akiba2019} of $109$ completed trials on synthetic validation data; the test split and real recordings are never used for selection (Appendix~D).

\section{Statistical Refinement}
\label{sec:refine}

The network gives a period that is good to a few percent, which is too coarse for a clean fold of a recording with many cycles: over 27 days, a relative error of $3.7\times10^{-4}$ already shifts the phase of a $0.1$-day period by $0.1$ cycle, a precision about $170$ times finer than one image column. Some predictions also land on a multiple of the true period. A second stage with no learned parameters addresses both, using only the first-stage period $P_0$ and the raw series. A harmonic test fits one Fourier design whose nested columns contain the rungs $2P_0$, $P_0$, $P_0/2$, $P_0/3$ and $P_0/4$, and moves to another rung only when an F test and the share of unexplained signal agree; its thresholds were fixed on synthetic validation data so that at least $97\%$ of correct periods stay unchanged. A Gauss--Newton polish \citep{nocedal2006} then refines the frequency continuously over a growing time span. No step folds the data at, or scores it against, a set of trial periods, and the fold statistic is used only for evaluation (Appendix~E).

\section{What Does the Network Read?}
\label{sec:reads}

The dm-dt representation provides a known spatial reference for analyzing what the network reads. Given the true period, the columns containing periodic evidence are determined by the bands at integer multiples of $P$. We use this structure to evaluate attribution and intervention methods against known image regions (definitions and per-seed values are in Appendix~F).

\paragraph{Attribution concentrates on the bands.}
We use integrated gradients \citep{sundararajan2017} to measure the contribution of each input pixel to the log-probability of the true period bin. The baseline is a time-shuffled image that preserves the sampling pattern but destroys periodicity. Summing absolute attribution over rows and channels gives the attribution assigned to each lag column. We quantify band preference by
\begin{equation}
    \mathrm{Lift} =
    \frac{\text{attribution share on band columns}}
         {\text{share of band columns}}.
\end{equation}
A lift of one indicates no preference for the bands. On synthetic data, the true band columns achieve a lift of $2.17$. Shifted bands at $0.77kP$ and $1.29kP$, corresponding to approximately $\pm0.11$ in $\log_{10}$ lag, achieve $1.81$ and $1.07$, respectively. Halfway positions achieve $1.07$, while a randomly initialized network achieves $1.62$ \citep{adebayo2018}. The true band lift exceeds each control separately for $61$--$91\%$ of series in every seed.

\paragraph{Removing the bands removes the evidence.}
We test whether these regions are necessary by replacing the band columns in both channels with their counterparts from the shuffled image. We measure the resulting drop in log-probability of the true period. On synthetic data, deleting the bands causes a drop of $1.19$ nats, compared with $0.53$ for halfway columns and $0.57$ for random columns. The band deletion causes a larger drop than halfway deletion for $81\%$ of series and than random deletion for $60\%$. On real recordings, band deletion also hurts more than halfway deletion.

\paragraph{A period representation builds up with depth.}
We probe the period token after each transformer layer using ridge regression to predict $\log_{10}P$. On synthetic data, its $R^2$ increases from $0.940$ after the first layer to $0.981$ after the eighth. At the eighth layer, the class token reaches $0.943$ and the mean patch representation $0.940$. Period information therefore becomes increasingly accessible in the dedicated period token.

\section{Experiments}
\label{sec:experiments}
\raggedbottom

The experiments ask three questions. Can the period be recovered from the dm-dt image alone, without scoring trial periods? Does this carry over to real recordings, where the true period is unknown? And do the predictions come from recurrence in the signal and not from shortcuts?

\begin{table}[!t]
\begin{minipage}{\columnwidth}
\centering\footnotesize
\resizebox{\textwidth}{!}{
\def\arraystretch{1.12}
\begin{tabular}{lcccc}
\toprule
Method & Synthetic & Synth. MAE & Real agreement & Fold win \\
\midrule
Lomb--Scargle (1 term)              & $0.599$ & $0.240$ & $0.815$ & -- \\
Lomb--Scargle (2 terms)             & $0.626$ & $0.255$ & $0.523$ & -- \\
Blancato et al., retrained          & $0.213$ & $0.111$ & $0.215$ & $0.344$ \\
Claytor/Schochet, retrained         & $0.733$ & $0.054$ & $0.381$ & $0.479$ \\
LightPred, retrained                & $0.885$ & $0.030$ & $0.520$ & $0.546$ \\
Periodogram input, same network     & $0.909 \pm 0.007$ & $0.025$ & $0.501$ & $0.538 \pm 0.016$ \\
\midrule
Ours, two channels (headline)       & $0.942 \pm 0.001$ & $0.017$ & $0.605 \pm 0.014$ & $0.597 \pm 0.011$ \\
Ours, density only (ablation)       & $0.937 \pm 0.002$ & $0.020$ & $0.685 \pm 0.005$ & $0.655 \pm 0.002$ \\
\bottomrule
\end{tabular}}
\captionof{table}{Synthetic accuracy (w10) with MAE in $\log_{10}P$, real agreement on the hold-out, and fold win on the hold-out. Real reference periods come from a periodogram search and need not be correct, so real agreement favours the periodogram. The retrained published models use one seed.}

\label{tab:main}
\end{minipage}
\end{table}

\paragraph{Setup.}
The synthetic test set holds $14{,}742$ series built from templates that never appear in training, so the true period is known. Accuracy there is the fraction of predictions within $10\%$ of the truth (w10), together with the mean absolute error in $\log_{10}P$ (MAE). The real set holds $68{,}990$ recordings whose reference period is shorter than a recording, and $6{,}753$ of them form a hold-out that no part of the synthetic data generator used. The real set is heavily skewed, since two of the ten classes make up $85\%$ of it and the other eight form a long tail, and its reference periods are search results. Accuracy is therefore measured on the synthetic test set, where the period is known and the classes are balanced. On the real set, the fraction of predictions within $10\%$ of the reference is called agreement and is not treated as accuracy, because it favors methods built like a periodogram.

The main real measure is fold quality, the phase dispersion statistic $\theta$ \citep{stellingwerf1978} of the recording folded at the period and averaged over bin origins, where a lower value means a tighter fold. A recording is counted only if the reference folds it ($\theta<0.7$), which holds for $4{,}161$ of the hold-out recordings. The \emph{fold win} is the fraction of these in which the refined period lies within $10\%$ of the reference and gives a smaller $\theta$. The harmonic condition is needed because $\theta$ favors longer periods (Appendix~G).

Two configurations are reported. The headline model has two input channels, density and wavelet. It was fixed on synthetic validation data before any real recording was scored, and every headline number is for it. The density-only ablation drops the wavelet channel and is better on every real measure, but choosing it after seeing the real results would be selection on the test data, so it stays an ablation. Results are means over three seeds, and the retrained published models use one seed. A seed sets the initialization and the batch order, and the data split is fixed. Real differences below two points are treated as ties, since the seed spread is about one point. Training details are in Appendix~D.

\paragraph{Main results.}
Table~\ref{tab:main} compares the model with a periodogram, with three published learned estimators, and with a periodogram input to the same network. The published models are retrained from scratch on the same split and scored in the same way, including the fold win after the same second stage. The only changes are those the task forces, namely ten-minute binning, a rescaled target, and dropping the smoothing step of LightPred, which would erase a third of the labels. All of the learned models fall below the headline model on synthetic accuracy, real agreement, and fold win. LightPred is the strongest, at $0.885$ on synthetic series and $0.520$ on real agreement. This shows how the published designs behave on this task, not on the data they were built for (Appendix~K).

On real agreement, every learned estimator trails a one-term periodogram ($0.815$), because the reference periods are themselves the highest Lomb--Scargle peak of each recording \citep{gao2025}: the periodogram is scored against the output of its own procedure, and agreement rewards reproducing that search (Appendix~C). On synthetic series with exact periods, the same periodogram is $34$ points behind the model ($0.599$ against $0.942$). When small-integer multiples of the reference are also accepted, the model's agreement rises to $0.80$ and the gap narrows from $21$ to $12$ points ($0.918$ for the periodogram). Harmonic choice also explains most of the difference between synthetic accuracy ($0.94$) and real agreement ($0.61$): accepting multiples of the reference recovers about $19$ of these $33$ points, and the real class mix accounts for $8$ more.

\paragraph{Fold quality on real recordings.}
The refined period of the headline model lies on the reference harmonic and folds tighter for $59.7\%$ of the hold-out recordings that the reference folds, against $65.5\%$ for the density-only ablation. It lands on the reference harmonic for $72.1\%$, and among those it folds tighter for $82.8\%$. See Appendix~I.

\paragraph{Second stage.}
On synthetic data the polish cuts the median relative error from $3.3\times10^{-3}$ to $2.6\times10^{-4}$, a $13$-fold gain, and leaves the harmonic unchanged. When the first-stage period is replaced by $kP$, the harmonic test keeps $97\%$ of correct periods and restores $46$ to $55\%$ of the injected errors. It repairs the pulsator classes. On real recordings the stage raises agreement within $1\%$ from $0.264$ to $0.422$. See Appendix~E and Appendix~I.

\paragraph{Ablations.}
Table~\ref{tab:ablation} changes one part of the model at a time, with three seeds per arm. The pair density carries what transfers. The density-only ablation is the best real model on every measure, with gains of $8.4$ points of agreement and $5.8$ of fold win at a cost of half a point on synthetic data. The two-dimensional density image beats a one-dimensional structure function and a periodogram under identical supervision, so the distribution of differences at each lag carries information that its moments do not. The distributional head matters most, since the scalar head loses $10$ points on synthetic data, $22$ on real agreement, and $14$ on fold win. The class losses and the lag-based positional initialization are not needed, since removing either changes every score by less than two points. Arms differ mainly in which harmonic they land on, and every arm with a distributional head wins $81$ to $84\%$ of the recordings on the reference harmonic (Appendix~J).

\begin{table}[!t]
\centering\footnotesize
\resizebox{0.48\textwidth}{!}{
\def\arraystretch{1.12}
\begin{tabular}{lcccc}
\toprule
Variant & Synthetic & Synth. MAE & Real agreement & Fold win \\
\midrule
Two channels (headline)      & $0.942 \pm 0.001$ & $0.0168$ & $0.608 \pm 0.012$ & $0.597 \pm 0.011$ \\
Density only                 & $0.937 \pm 0.002$ & $0.0199$ & $0.692 \pm 0.004$ & $0.655 \pm 0.002$ \\
Wavelet only                 & $0.934 \pm 0.002$ & $0.0175$ & $0.574 \pm 0.008$ & $0.566 \pm 0.013$ \\
Periodogram tokens           & $0.909 \pm 0.007$ & $0.0248$ & $0.511 \pm 0.023$ & $0.538 \pm 0.016$ \\
Structure-function tokens    & $0.918 \pm 0.003$ & $0.0262$ & $0.642 \pm 0.004$ & $0.619 \pm 0.009$ \\
No auxiliary losses          & $0.939 \pm 0.000$ & $0.0179$ & $0.618 \pm 0.003$ & $0.606 \pm 0.008$ \\
Scalar head (Huber)          & $0.844 \pm 0.004$ & $0.0317$ & $0.389 \pm 0.006$ & $0.455 \pm 0.005$ \\
Random positional init       & $0.942 \pm 0.000$ & $0.0169$ & $0.618 \pm 0.004$ & $0.603 \pm 0.004$ \\
\bottomrule
\end{tabular}}
\captionof{table}{Ablations with three seeds per arm. Real agreement is on all $68{,}990$ recordings and fold win is on the hold-out. Each arm differs from the two-channel model in one respect. The class loss and the supervised contrastive loss are removed together.}
\label{tab:ablation}
\end{table}

\paragraph{Controls.}
Four controls test whether the predictions come from recurrence. \emph{Time order.} Shuffling the values of each series across its own sampling times removes the temporal order and keeps the rest. Accuracy falls from $0.945$ to $0.038$ on synthetic series and agreement falls from $0.729$ to $0.037$ on real recordings. \emph{Class prior.} Predicting the median period of the true class gives $0.201$ on synthetic series and $0.096$ on the real hold-out, far below the model ($0.942$ and $0.605$). \emph{Class-blind periods.} Test series repainted at periods drawn uniformly in $\log P$, ignoring the class, are placed within $10\%$ for $0.833$, and for $0.798$ of the $62\%$ that lie outside the training range of their class, where a class prior recovers none. \emph{Wrong class.} The class head is right on $50\%$ of real recordings (chance $10\%$), yet the period is within $10\%$ for $0.712$ of those and for $0.506$ of the rest, so the period does not go through the class. The class head is a diagnostic of the shared representation and not a classifier (Appendix~M).

\paragraph{Decoding and uncertainty.}
Expectation decoding falls between modes when the distribution has two peaks. Arg-max and local-mode decoding give the same result and add about two points of real agreement for the headline model ($0.608$ to $0.629$) and for the density-only ablation ($0.692$ to $0.710$). On synthetic data the change is half a point. The tables use expectation decoding, which is the lower of the two. The width of the distribution ranks errors with an AUROC of $0.91$ on synthetic data and $0.72$ on real recordings, and keeping the narrowest $70\%$ of predictions raises real hold-out agreement from $0.605$ to $0.727$, which gives a reject option that a periodogram peak does not provide (Appendix~N).

\paragraph{Cost.}
Building the image from all pairs takes about $14$\,ms per recording on one GPU with both channels ($10$\,ms for density only), the network $0.5$\,ms, and the second stage $10.9$\,ms, against $12$\,ms for a one-term periodogram on a CPU.

\section{Generalization Across Domains}
\label{sec:generalization}

We examine whether the proposed representation and estimation procedure extend beyond the primary setting. We consider three additional applications: repetition counting in video, period estimation in physical recordings, and detection of biological rhythms. These settings provide different forms of supervision, ranging from benchmark annotations to physically determined periods and catalogue measurements. Table~\ref{tab:other} summarizes the results.

\begin{table}[t]
\centering\small
\setlength{\tabcolsep}{2.2pt}
\begin{tabular}{@{}llcc@{}}
\toprule
Data & Measure & Ours & Best other \\
\midrule
Kepler, 90 d            & fold win $\uparrow$ & $\mathbf{0.852}$ & $0.688$ (LS) \\
\quad 25\% of points    & fold win $\uparrow$ & $\mathbf{0.753}$ & $0.652$ (LS) \\
\quad first 27 d        & fold win $\uparrow$ & $0.184$ & $0.172$ (LS) \\
Tides, 60 d             & tighter / looser    & $\mathbf{1{,}017} / 752$ & vs.\ LS \\
                        & tighter / looser    & $\mathbf{770} / 731$ & vs.\ harm.\ LS \\
Circadian, 2 h          & ROC-AUC $\uparrow$  & $\mathbf{0.966}$ & $0.931$ (ARSER) \\
UCFRep                  & MAE $\downarrow$ / OBO $\uparrow$ & $0.608 / \mathbf{0.457}$ & $\mathbf{0.461} / 0.333$ \\
QUVA                    & MAE $\downarrow$ / OBO $\uparrow$ & $\mathbf{0.311} / \mathbf{0.563}$ & $0.495 / 0.250$ \\
\bottomrule
\end{tabular}\vspace{-0.5em}
\caption{Other recordings (details in Appendix~O). Kepler: fine-tuned on catalogue periods, fold win over the $2{,}204$ stars the catalogue folds; thinned rows not retrained. All rows: three-seed means; circadian at noise $0.3$. Video: trained on RepCount only, evaluated without fine-tuning; best other: FRRC~\citep{li2023frrc}, the lowest published MAE among exemplar-free counters trained on RepCount. LS: Lomb--Scargle periodogram; OBO: off-by-one accuracy.}
\label{tab:other}
\end{table}

\paragraph{Repetition counting in video.}
We extend the same representation and network to repetition counting in video. Each video is represented by the first principal component of its per-frame DINOv3 features \citep{simeoni2025dinov3}, producing a one-dimensional signal of visual change over time. DINOv3 is frozen and only produces this series; our network is the only trained part. We apply the same dm-dt construction and period estimation model, without introducing a video-specific architecture. We train only on RepCount \citep{hu2022transrac} and evaluate without fine-tuning on QUVA \citep{runia2018quva} and UCFRep \citep{zhang2020ucfrep}, following the standard cross-dataset protocol. On QUVA, our method achieves both lower MAE and higher off-by-one accuracy than every published exemplar-free counter trained on RepCount. On UCFRep, it achieves the best off-by-one accuracy among exemplar-free counters, although its MAE remains higher than the best competing method. A periodogram and an FFT on the same DINOv3 series reach a QUVA MAE of $0.579$ and $0.560$ ($0.624$ and $0.620$ on UCFRep), so the gain comes from the dm-dt image and network and not from the features. The network is initialized from a period model trained on wrist pulse recordings \citep{reiss2019dalia}, and the numbers are means over three training seeds; per-seed values are in Appendix~O.1.

\paragraph{Periodicity in physical recordings.}
We evaluate the method on tide-gauge records and Kepler light curves. For tide gauges \citep{caldwell2015}, the periods are determined by the orbits of the Moon and Sun. On $2{,}023$ held-out 60-day windows, thinned to $60$ to $120$ irregular samples, the model folds the dense record tighter than a periodogram for $1{,}017$ windows and looser for $752$ (three-seed means). Against a harmonic periodogram the split is $770$ to $731$. We also evaluate transfer to Kepler \citep{borucki2010} using catalogue periods \citep{mcquillan2014,kirk2016}. After fine-tuning on the catalogue labels, the model lands on the catalogue harmonic and folds tighter than the catalogue period for $85.2\%$ of the $2{,}204$ held-out stars that the catalogue folds, compared with $68.8\%$ for a refined periodogram. Without retraining, it retains an advantage when evaluated on a random quarter of each recording and matches the periodogram on a shorter, 27-day window, where training from scratch fails (Appendix~O.2, Appendix~O.4).

\paragraph{Detecting biological rhythms.}
Finally, we evaluate the representation on the TimeTrial synthetic circadian gene-expression benchmark \citep{nesscohn2020}. Since cycling labels are known by construction, this setting provides a controlled test of periodicity detection in biological measurements. The model achieves a ROC-AUC of $0.966$, compared with $0.931$ for ARSER \citep{yang2010arser}, and also performs better than JTK\_CYCLE \citep{hughes2010}, RAIN \citep{thaben2014}, and BooteJTK \citep{hutchison2018} (Appendix~O.3).

\section{Discussion}

The results show that period estimation can be treated as locating a shifted band pattern rather than searching over candidate periods. Shuffling time order destroys this structure, reducing synthetic accuracy from $0.945$ to $0.038$ and real agreement from $0.729$ to $0.037$. Attribution and deletion analyses further confirm the importance of these bands on synthetic data, while a linear probe improves from $R^2=0.940$ after block 1 to $0.981$ after block 8. The two-dimensional density image also outperforms the one-dimensional structure function and periodogram tokens, showing that pairwise value-difference distributions retain information lost by summary statistics. The distributional head is important to this result, with its replacement by a scalar head reducing synthetic accuracy by $10$ points, real agreement by $22$, and fold win by $14$. Beyond period estimation, the same representation transfers to repetition counting on QUVA, where it outperforms periodogram and FFT baselines without fine-tuning, as well as to tide-gauge and circadian data. Unlike RepNet's self-similarity matrix, dm-dt indexes pairwise relationships by time difference, removing the need for a fixed frame rate. 

\section{Conclusion}

In this work, we present direct period regression from a dm-dt image, a pairwise representation of an irregularly sampled signal. On synthetic series, attribution and deletion analyses show that predictions rely on the spatial bands encoding the period. The same representation and network count repetitions in video, fold tide-gauge records tighter than a periodogram, and recover catalogue periods on a second stellar survey with a tighter fold more often than a periodogram. These results show how pairwise structure can turn periodicity into a visual pattern that a vision model reads directly, without searching over trial periods.

\section*{LLM Usage Statement}
We used Claude (Anthropic) and ChatGPT (OpenAI) through the Claude Code agent and the AI assistant built into the Cursor code editor. Code and experiments: the tools wrote and tested parts of the data-generation, training, evaluation, refinement, and baseline-retraining code, and ran experiments specified by the authors. Figures: they wrote the plotting scripts for the result figures. Ideation and analysis: they gave feedback on experimental design, ablations, controls, and the analysis of results. Related work: they searched for and summarized literature, and every cited work was checked against its source. Text: they edited parts of the paper and the supplementary material, including editing for grammar and length. No data set, label or reported number was generated by these tools; numbers come from the run outputs. The authors take full responsibility for the content of this paper.

{
    \small
    \bibliographystyle{ieeenat_fullname}
    \bibliography{references}

\begin{thebibliography}{58}
\providecommand{\natexlab}[1]{#1}
\providecommand{\url}[1]{\texttt{#1}}
\expandafter\ifx\csname urlstyle\endcsname\relax
  \providecommand{\doi}[1]{doi: #1}\else
  \providecommand{\doi}{doi: \begingroup \urlstyle{rm}\Url}\fi

\bibitem[Adebayo et~al.(2018)Adebayo, Gilmer, Muelly, Goodfellow, Hardt, and Kim]{adebayo2018}
Julius Adebayo, Justin Gilmer, Michael Muelly, Ian Goodfellow, Moritz Hardt, and Been Kim.
\newblock Sanity checks for saliency maps.
\newblock In \emph{Advances in Neural Information Processing Systems}, 2018.

\bibitem[Akiba et~al.(2019)Akiba, Sano, Yanase, Ohta, and Koyama]{akiba2019}
Takuya Akiba, Shotaro Sano, Toshihiko Yanase, Takeru Ohta, and Masanori Koyama.
\newblock Optuna: A next-generation hyperparameter optimization framework.
\newblock In \emph{Proceedings of the 25th ACM SIGKDD International Conference on Knowledge Discovery and Data Mining}, pages 2623--2631, 2019.

\bibitem[Blancato et~al.(2022)Blancato, Ness, Huber, Lu, and Angus]{blancato2022}
Kirsten Blancato, Melissa~K Ness, Daniel Huber, Yuxi Lu, and Ruth Angus.
\newblock Data-driven derivation of stellar properties from photometric time series data using convolutional neural networks.
\newblock \emph{The Astrophysical Journal}, 933\penalty0 (2):\penalty0 241, 2022.

\bibitem[Borucki et~al.(2010)Borucki, Koch, Basri, Batalha, Brown, Caldwell, Caldwell, Christensen-Dalsgaard, Cochran, DeVore, Dunham, Dupree, et~al.]{borucki2010}
William~J. Borucki, David Koch, Gibor Basri, Natalie Batalha, Timothy Brown, Douglas Caldwell, John Caldwell, J{\o}rgen Christensen-Dalsgaard, William~D. Cochran, Edna DeVore, Edward~W. Dunham, Andrea~K. Dupree, et~al.
\newblock {Kepler} planet-detection mission: Introduction and first results.
\newblock \emph{Science}, 327\penalty0 (5968):\penalty0 977--980, 2010.

\bibitem[Caldwell et~al.(2015)Caldwell, Merrifield, and Thompson]{caldwell2015}
Patrick~C. Caldwell, Mark~A. Merrifield, and Philip~R. Thompson.
\newblock Sea level measured by tide gauges from global oceans -- the {Joint Archive for Sea Level} holdings ({NCEI} accession 0019568), version 5.5.
\newblock NOAA National Centers for Environmental Information, Dataset, 2015.

\bibitem[Claytor et~al.(2022)Claytor, van Saders, Llama, Sadowski, Quach, and Avallone]{claytor2022}
Zachary~R. Claytor, Jennifer~L. van Saders, Joe Llama, Peter Sadowski, Brandon Quach, and Ellis Avallone.
\newblock Recovery of {TESS} stellar rotation periods using deep learning.
\newblock \emph{The Astrophysical Journal}, 927\penalty0 (2):\penalty0 219, 2022.
\newblock arXiv:2104.14566.

\bibitem[Donoso-Oliva et~al.(2023)Donoso-Oliva, Becker, Protopapas, Cabrera-Vives, Vishnu, and Vardhan]{donoso2023}
C. Donoso-Oliva, I. Becker, P. Protopapas, G. Cabrera-Vives, M. Vishnu, and H. Vardhan.
\newblock {ASTROMER}: A transformer-based embedding for the representation of light curves.
\newblock \emph{Astronomy \& Astrophysics}, 670:\penalty0 A54, 2023.
\newblock arXiv:2205.01677.

\bibitem[Dosovitskiy et~al.(2021)Dosovitskiy, Beyer, Kolesnikov, Weissenborn, Zhai, Unterthiner, Dehghani, Minderer, Heigold, Gelly, Uszkoreit, and Houlsby]{dosovitskiy2021}
Alexey Dosovitskiy, Lucas Beyer, Alexander Kolesnikov, Dirk Weissenborn, Xiaohua Zhai, Thomas Unterthiner, Mostafa Dehghani, Matthias Minderer, Georg Heigold, Sylvain Gelly, Jakob Uszkoreit, and Neil Houlsby.
\newblock An image is worth 16x16 words: Transformers for image recognition at scale.
\newblock In \emph{International Conference on Learning Representations}, 2021.

\bibitem[Dwibedi et~al.(2020)Dwibedi, Aytar, Tompson, Sermanet, and Zisserman]{dwibedi2020repnet}
Debidatta Dwibedi, Yusuf Aytar, Jonathan Tompson, Pierre Sermanet, and Andrew Zisserman.
\newblock Counting out time: Class agnostic video repetition counting in the wild.
\newblock In \emph{2020 IEEE/CVF Conference on Computer Vision and Pattern Recognition (CVPR)}, pages 10384--10393. IEEE, 2020.

\bibitem[Eckmann et~al.(1987)Eckmann, Kamphorst, and Ruelle]{eckmann1987}
J.-P. Eckmann, S.~Oliffson Kamphorst, and D. Ruelle.
\newblock Recurrence plots of dynamical systems.
\newblock \emph{Europhysics Letters}, 4\penalty0 (9):\penalty0 973--977, 1987.

\bibitem[Est\'evez et~al.(2010)Est\'evez, Huijse, Zegers, Pr\'incipe, and Protopapas]{estevez2010}
Pablo~A. Est\'evez, Pablo Huijse, Pablo Zegers, Jos\'e~C. Pr\'incipe, and Pavlos Protopapas.
\newblock Period detection in light curves from astronomical objects using correntropy.
\newblock In \emph{International Joint Conference on Neural Networks (IJCNN)}, pages 1--7, 2010.

\bibitem[Farebrother et~al.(2024)Farebrother, Orbay, Vuong, Ali~Ta{\"\i}ga, Chebotar, Xiao, Irpan, Levine, Castro, Faust, Kumar, and Agarwal]{farebrother2024}
Jesse Farebrother, Jordi Orbay, Quan Vuong, Adrien Ali~Ta{\"\i}ga, Yevgen Chebotar, Ted Xiao, Alex Irpan, Sergey Levine, Pablo~Samuel Castro, Aleksandra Faust, Aviral Kumar, and Rishabh Agarwal.
\newblock Stop regressing: Training value functions via classification for scalable deep {RL}.
\newblock In \emph{Proceedings of the 41st International Conference on Machine Learning}, pages 13049--13071. PMLR, 2024.

\bibitem[Gao et~al.(2025)Gao, Chen, Wang, and Liu]{gao2025}
Xinyi Gao, Xiaodian Chen, Shu Wang, and Jifeng Liu.
\newblock Classification of periodic variable stars from {TESS}.
\newblock \emph{The Astrophysical Journal Supplement Series}, 276\penalty0 (2):\penalty0 57, 2025.
\newblock Catalog J/ApJS/276/57.

\bibitem[Gomes et~al.(2024)Gomes, Del~Sordo, and Torgo]{gomes2024xgboost}
Nuno R.~C. Gomes, Fabio Del~Sordo, and Lu\'is Torgo.
\newblock Predicting stellar rotation periods using {XGBoost}.
\newblock \emph{Astronomy \& Astrophysics}, 690:\penalty0 A131, 2024.
\newblock arXiv:2305.02407.

\bibitem[Graham et~al.(2013{\natexlab{a}})Graham, Drake, Djorgovski, Mahabal, and Donalek]{graham2013a}
M.~J. Graham, A.~J. Drake, S.~G. Djorgovski, A.~A. Mahabal, and C. Donalek.
\newblock Using conditional entropy to identify periodicity.
\newblock \emph{Monthly Notices of the Royal Astronomical Society}, 434\penalty0 (3):\penalty0 2629--2635, 2013{\natexlab{a}}.
\newblock arXiv:1306.6664.

\bibitem[Graham et~al.(2013{\natexlab{b}})Graham, Drake, Djorgovski, Mahabal, Donalek, Duan, and Maker]{graham2013b}
M.~J. Graham, A.~J. Drake, S.~G. Djorgovski, A.~A. Mahabal, C. Donalek, V. Duan, and A. Maker.
\newblock A comparison of period finding algorithms.
\newblock \emph{Monthly Notices of the Royal Astronomical Society}, 434\penalty0 (4):\penalty0 3423--3444, 2013{\natexlab{b}}.
\newblock arXiv:1307.2209.

\bibitem[Hu et~al.(2022)Hu, Dong, Zhao, Lian, Li, and Gao]{hu2022transrac}
Huazhang Hu, Sixun Dong, Yiqun Zhao, Dongze Lian, Zhengxin Li, and Shenghua Gao.
\newblock {TransRAC}: Encoding multi-scale temporal correlation with transformers for repetitive action counting.
\newblock In \emph{Proceedings of the IEEE/CVF Conference on Computer Vision and Pattern Recognition (CVPR)}, pages 18991--19000, 2022.

\bibitem[Hughes et~al.(2010)Hughes, Hogenesch, and Kornacker]{hughes2010}
Michael~E. Hughes, John~B. Hogenesch, and Karl Kornacker.
\newblock {JTK\_CYCLE}: An efficient nonparametric algorithm for detecting rhythmic components in genome-scale data sets.
\newblock \emph{Journal of Biological Rhythms}, 25\penalty0 (5):\penalty0 372--380, 2010.

\bibitem[Hutchison et~al.(2018)Hutchison, Allada, and Dinner]{hutchison2018}
Alan~L. Hutchison, Ravi Allada, and Aaron~R. Dinner.
\newblock Bootstrapping and empirical {Bayes} methods improve rhythm detection in sparsely sampled data.
\newblock \emph{Journal of Biological Rhythms}, 33\penalty0 (4):\penalty0 339--349, 2018.

\bibitem[Imani and White(2018)]{imani2018}
Ehsan Imani and Martha White.
\newblock Improving regression performance with distributional losses.
\newblock In \emph{Proceedings of the 35th International Conference on Machine Learning}, pages 2157--2166. PMLR, 2018.

\bibitem[Kamai and Perets(2025)]{kamai2025lightpred}
Ilay Kamai and Hagai~B Perets.
\newblock Accurate and robust stellar rotation periods catalog for 82771 {Kepler} stars using deep learning.
\newblock \emph{The Astronomical Journal}, 169\penalty0 (2):\penalty0 59, 2025.

\bibitem[Khosla et~al.(2020)Khosla, Teterwak, Wang, Sarna, Tian, Isola, Maschinot, Liu, and Krishnan]{khosla2020}
Prannay Khosla, Piotr Teterwak, Chen Wang, Aaron Sarna, Yonglong Tian, Phillip Isola, Aaron Maschinot, Ce Liu, and Dilip Krishnan.
\newblock Supervised contrastive learning.
\newblock In \emph{Advances in Neural Information Processing Systems}, pages 18661--18673, 2020.

\bibitem[Kirk et~al.(2016)Kirk, Conroy, Pr{\v{s}}a, Abdul-Masih, Kochoska, Matijevi{\v{c}}, Hambleton, Barclay, Bloemen, Boyajian, et~al.]{kirk2016}
Brian Kirk, Kyle Conroy, Andrej Pr{\v{s}}a, Michael Abdul-Masih, Angela Kochoska, Gal Matijevi{\v{c}}, Kelly Hambleton, Thomas Barclay, Steven Bloemen, Tabetha Boyajian, et~al.
\newblock {Kepler} eclipsing binary stars. {VII}. the catalog of eclipsing binaries found in the entire {Kepler} data set.
\newblock \emph{The Astronomical Journal}, 151\penalty0 (3):\penalty0 68, 2016.

\bibitem[Kov\'acs et~al.(2002)Kov\'acs, Zucker, and Mazeh]{kovacs2002}
G. Kov\'acs, S. Zucker, and T. Mazeh.
\newblock A box-fitting algorithm in the search for periodic transits.
\newblock \emph{Astronomy \& Astrophysics}, 391:\penalty0 369--377, 2002.

\bibitem[Li et~al.(2023{\natexlab{a}})Li, Chen, Wang, and Liu]{li2023frrc}
Jianing Li, Bowen Chen, Zhiyong Wang, and Honghai Liu.
\newblock Full resolution repetition counting.
\newblock In \emph{Intelligent Robotics and Applications (ICIRA 2023)}, pages 563--574. Springer, 2023{\natexlab{a}}.

\bibitem[Li et~al.(2023{\natexlab{b}})Li, Li, and Yan]{li2023vitst}
Zekun Li, Shiyang Li, and Xifeng Yan.
\newblock Time series as images: Vision transformer for irregularly sampled time series.
\newblock In \emph{Advances in Neural Information Processing Systems}, 2023{\natexlab{b}}.

\bibitem[Lohia and Mahabal(2026)]{dataset2026}
Tejas Lohia and Ashish Mahabal.
\newblock Synthetic training sets no easier than the survey: Difficulty-calibrated {TESS} light curves for machine learning, 2026.
\newblock https://zenodo.org/records/23195170.

\bibitem[Lomb(1976)]{lomb1976}
N.~R. Lomb.
\newblock Least-squares frequency analysis of unequally spaced data.
\newblock \emph{Astrophysics and Space Science}, 39\penalty0 (2):\penalty0 447--462, 1976.

\bibitem[Mahabal et~al.(2017)Mahabal, Sheth, Gieseke, Pai, Djorgovski, Drake, and Graham]{mahabal2017}
Ashish Mahabal, Kshiteej Sheth, Fabian Gieseke, Akshay Pai, S.~George Djorgovski, Andrew Drake, and Matthew Graham.
\newblock Deep-learnt classification of light curves.
\newblock In \emph{IEEE Symposium Series on Computational Intelligence (SSCI)}, pages 1--8, 2017.

\bibitem[McQuillan et~al.(2014)McQuillan, Mazeh, and Aigrain]{mcquillan2014}
A. McQuillan, T. Mazeh, and S. Aigrain.
\newblock Rotation periods of 34,030 {Kepler} main-sequence stars: The full autocorrelation sample.
\newblock \emph{The Astrophysical Journal Supplement Series}, 211\penalty0 (2):\penalty0 24, 2014.

\bibitem[Monsalves et~al.(2024)Monsalves, Jaque~Arancibia, Bayo, S\'anchez-S\'aez, Angeloni, Damke, and Segura Van~de Perre]{monsalves2024}
N. Monsalves, M. Jaque~Arancibia, A. Bayo, P. S\'anchez-S\'aez, R. Angeloni, G. Damke, and J. Segura Van~de Perre.
\newblock Application of convolutional neural networks to time domain astrophysics. {2D} image analysis of {OGLE} light curves.
\newblock \emph{Astronomy \& Astrophysics}, 691:\penalty0 A106, 2024.

\bibitem[Naul et~al.(2018)Naul, Bloom, P\'erez, and van~der Walt]{naul2018}
Brett Naul, Joshua~S. Bloom, Fernando P\'erez, and St\'efan van~der Walt.
\newblock A recurrent neural network for classification of unevenly sampled variable stars.
\newblock \emph{Nature Astronomy}, 2\penalty0 (2):\penalty0 151--155, 2018.
\newblock arXiv:1711.10609.

\bibitem[Ness-Cohn et~al.(2020)Ness-Cohn, Iwanaszko, Kath, Allada, and Braun]{nesscohn2020}
Elan Ness-Cohn, Marta Iwanaszko, William~L. Kath, Ravi Allada, and Rosemary Braun.
\newblock {TimeTrial}: An interactive application for optimizing the design and analysis of transcriptomic time-series data in circadian biology research.
\newblock \emph{Journal of Biological Rhythms}, 35\penalty0 (5):\penalty0 439--451, 2020.

\bibitem[Nocedal and Wright(2006)]{nocedal2006}
Jorge Nocedal and Stephen~J. Wright.
\newblock \emph{Numerical Optimization}.
\newblock Springer, New York, 2 edition, 2006.

\bibitem[Reiss et~al.(2019)Reiss, Indlekofer, Schmidt, and Van~Laerhoven]{reiss2019dalia}
Attila Reiss, Ina Indlekofer, Philip Schmidt, and Kristof Van~Laerhoven.
\newblock Deep {PPG}: Large-scale heart rate estimation with convolutional neural networks.
\newblock \emph{Sensors}, 19\penalty0 (14):\penalty0 3079, 2019.

\bibitem[Ricker et~al.(2015)Ricker, Winn, Vanderspek, et~al.]{ricker2015}
George~R. Ricker, Joshua~N. Winn, Roland Vanderspek, et~al.
\newblock {Transiting Exoplanet Survey Satellite (TESS)}.
\newblock \emph{Journal of Astronomical Telescopes, Instruments, and Systems}, 1\penalty0 (1):\penalty0 014003, 2015.

\bibitem[Rousseeuw and Croux(1993)]{rousseeuw1993}
Peter~J. Rousseeuw and Christophe Croux.
\newblock Alternatives to the median absolute deviation.
\newblock \emph{Journal of the American Statistical Association}, 88\penalty0 (424):\penalty0 1273--1283, 1993.

\bibitem[Runia et~al.(2018)Runia, Snoek, and Smeulders]{runia2018quva}
Tom F.~H. Runia, Cees G.~M. Snoek, and Arnold W.~M. Smeulders.
\newblock Real-world repetition estimation by div, grad and curl.
\newblock In \emph{Proceedings of the IEEE Conference on Computer Vision and Pattern Recognition (CVPR)}, pages 9009--9017, 2018.

\bibitem[Scargle(1982)]{scargle1982}
J.~D. Scargle.
\newblock Studies in astronomical time series analysis. {II}. statistical aspects of spectral analysis of unevenly spaced data.
\newblock \emph{The Astrophysical Journal}, 263:\penalty0 835--853, 1982.

\bibitem[Schochet et~al.(2026)Schochet, Planet, Claytor, Tayar, and Feinstein]{schochet2026}
Meir~E. Schochet, Penelope Planet, Zachary~R. Claytor, Jamie Tayar, and Adina~D. Feinstein.
\newblock 200,000+ deep learning-inferred periods of stellar variability from the {All-Sky Automated Survey for Supernovae}.
\newblock \emph{The Astrophysical Journal Supplement Series}, 282\penalty0 (1):\penalty0 10, 2026.
\newblock arXiv:2509.14423.

\bibitem[Schwarzenberg-Czerny(1989)]{schwarzenberg1989}
A. Schwarzenberg-Czerny.
\newblock On the advantage of using analysis of variance for period search.
\newblock \emph{Monthly Notices of the Royal Astronomical Society}, 241\penalty0 (2):\penalty0 153--165, 1989.

\bibitem[Sim{\'e}oni et~al.(2025)Sim{\'e}oni, Vo, Seitzer, Baldassarre, Oquab, Jose, Khalidov, Szafraniec, Yi, Ramamonjisoa, Massa, Haziza, Wehrstedt, Wang, Darcet, Moutakanni, Sentana, Roberts, Vedaldi, Tolan, Brandt, Couprie, Mairal, J{\'e}gou, Labatut, and Bojanowski]{simeoni2025dinov3}
Oriane Sim{\'e}oni, Huy~V. Vo, Maximilian Seitzer, Federico Baldassarre, Maxime Oquab, Cijo Jose, Vasil Khalidov, Marc Szafraniec, Seungeun Yi, Micha{\"e}l Ramamonjisoa, Francisco Massa, Daniel Haziza, Luca Wehrstedt, Jianyuan Wang, Timoth{\'e}e Darcet, Th{\'e}o Moutakanni, Leonel Sentana, Claire Roberts, Andrea Vedaldi, Jamie Tolan, John Brandt, Camille Couprie, Julien Mairal, Herv{\'e} J{\'e}gou, Patrick Labatut, and Piotr Bojanowski.
\newblock {DINOv3}.
\newblock \emph{arXiv preprint arXiv:2508.10104}, 2025.

\bibitem[Simonetti et~al.(1985)Simonetti, Cordes, and Heeschen]{simonetti1985}
John~H. Simonetti, James~M. Cordes, and David~S. Heeschen.
\newblock Flicker of extragalactic radio sources at two frequencies.
\newblock \emph{The Astrophysical Journal}, 296:\penalty0 46--59, 1985.

\bibitem[Stellingwerf(1978)]{stellingwerf1978}
R.~F. Stellingwerf.
\newblock Period determination using phase dispersion minimization.
\newblock \emph{The Astrophysical Journal}, 224:\penalty0 953--960, 1978.

\bibitem[Sundararajan et~al.(2017)Sundararajan, Taly, and Yan]{sundararajan2017}
Mukund Sundararajan, Ankur Taly, and Qiqi Yan.
\newblock Axiomatic attribution for deep networks.
\newblock In \emph{Proceedings of the 34th International Conference on Machine Learning}, 2017.

\bibitem[Szegedy et~al.(2016)Szegedy, Vanhoucke, Ioffe, Shlens, and Wojna]{szegedy2016}
Christian Szegedy, Vincent Vanhoucke, Sergey Ioffe, Jon Shlens, and Zbigniew Wojna.
\newblock Rethinking the inception architecture for computer vision.
\newblock In \emph{IEEE Conference on Computer Vision and Pattern Recognition}, pages 2818--2826, 2016.

\bibitem[Thaben and Westermark(2014)]{thaben2014}
Paul~F. Thaben and P{\aa}l~O. Westermark.
\newblock Detecting rhythms in time series with {RAIN}.
\newblock \emph{Journal of Biological Rhythms}, 29\penalty0 (6):\penalty0 391--400, 2014.

\bibitem[Torrence and Compo(1998)]{torrence1998}
Christopher Torrence and Gilbert~P. Compo.
\newblock A practical guide to wavelet analysis.
\newblock \emph{Bulletin of the American Meteorological Society}, 79\penalty0 (1):\penalty0 61--78, 1998.

\bibitem[VanderPlas(2018)]{vanderplas2018}
J.~T. VanderPlas.
\newblock Understanding the {Lomb--Scargle} periodogram.
\newblock \emph{The Astrophysical Journal Supplement Series}, 236\penalty0 (1):\penalty0 16, 2018.

\bibitem[Wang and Oates(2015)]{wang2015gaf}
Zhiguang Wang and Tim Oates.
\newblock Imaging time-series to improve classification and imputation.
\newblock In \emph{Proceedings of the 24th International Joint Conference on Artificial Intelligence (IJCAI)}, pages 3939--3945, 2015.

\bibitem[Wen et~al.(2021)Wen, He, Sun, Zhang, Ke, and Xu]{wen2021robustperiod}
Qingsong Wen, Kai He, Liang Sun, Yingying Zhang, Min Ke, and Huan Xu.
\newblock {RobustPeriod}: Robust time-frequency mining for multiple periodicity detection.
\newblock In \emph{Proceedings of the 2021 International Conference on Management of Data (SIGMOD)}, pages 2328--2337, 2021.

\bibitem[Wu et~al.(2021)Wu, Xiao, Codella, Liu, Dai, Yuan, and Zhang]{cvt}
Haiping Wu, Bin Xiao, Noel Codella, Mengchen Liu, Xiyang Dai, Lu Yuan, and Lei Zhang.
\newblock {CvT}: Introducing convolutions to vision transformers.
\newblock In \emph{Proceedings of the IEEE/CVF International Conference on Computer Vision (ICCV)}, pages 22--31, 2021.

\bibitem[Wu et~al.(2023)Wu, Hu, Liu, Zhou, Wang, and Long]{wu2023timesnet}
Haixu Wu, Tengge Hu, Yong Liu, Hang Zhou, Jianmin Wang, and Mingsheng Long.
\newblock {TimesNet}: Temporal {2D}-variation modeling for general time series analysis.
\newblock In \emph{International Conference on Learning Representations (ICLR)}, 2023.

\bibitem[Xiao et~al.(2021)Xiao, Singh, Mintun, Darrell, Doll\'{a}r, and Girshick]{earlyconv}
Tete Xiao, Mannat Singh, Eric Mintun, Trevor Darrell, Piotr Doll\'{a}r, and Ross Girshick.
\newblock Early convolutions help transformers see better.
\newblock In \emph{Advances in Neural Information Processing Systems}, pages 30392--30400, 2021.

\bibitem[Xu et~al.(2022)Xu, Zhu, Li, Li, Zheng, Qiu, and Zhao]{xu2022}
Xiao-Hui Xu, Qing-Feng Zhu, Xu-Zhi Li, Bin Li, Hang Zheng, Jin-Sheng Qiu, and Hai-Bin Zhao.
\newblock A new period determination method for periodic variable stars.
\newblock \emph{Publications of the Astronomical Society of the Pacific}, 134\penalty0 (1041):\penalty0 114507, 2022.

\bibitem[Yang and Su(2010)]{yang2010arser}
Rendong Yang and Zhen Su.
\newblock Analyzing circadian expression data by harmonic regression based on autoregressive spectral estimation.
\newblock \emph{Bioinformatics}, 26\penalty0 (12):\penalty0 i168--i174, 2010.

\bibitem[Zhang et~al.(2020)Zhang, Xu, Han, and He]{zhang2020ucfrep}
Huaidong Zhang, Xuemiao Xu, Guoqiang Han, and Shengfeng He.
\newblock Context-aware and scale-insensitive temporal repetition counting.
\newblock In \emph{Proceedings of the IEEE/CVF Conference on Computer Vision and Pattern Recognition (CVPR)}, pages 667--675, 2020.

\bibitem[Zhang and Bloom(2021)]{zhang2021}
Keming Zhang and Joshua~S. Bloom.
\newblock Classification of periodic variable stars with novel cyclic-permutation invariant neural networks.
\newblock \emph{Monthly Notices of the Royal Astronomical Society}, 505\penalty0 (1):\penalty0 515--522, 2021.

\end{thebibliography}
}

\clearpage
\renewcommand{\topfraction}{0.8}
\renewcommand{\bottomfraction}{0.8}
\renewcommand{\textfraction}{0.07}
\renewcommand{\floatpagefraction}{0.85}
\renewcommand{\dbltopfraction}{0.9}
\renewcommand{\dblfloatpagefraction}{0.85}
\setcounter{topnumber}{2}
\setcounter{bottomnumber}{2}
\setcounter{totalnumber}{3}
\setcounter{dbltopnumber}{1}
\setlength{\textfloatsep}{8pt plus 2pt minus 2pt}
\setlength{\dbltextfloatsep}{8pt plus 2pt minus 2pt}
\setlength{\intextsep}{6pt plus 2pt minus 2pt}
\setlength{\floatsep}{6pt plus 2pt minus 2pt}
\setlength{\dblfloatsep}{6pt plus 2pt minus 2pt}
\raggedbottom
\maketitlesupplementary

\providecommand{\wten}{w_{10}}
\providecommand{\R}{\mathbb{R}}
\providecommand{\Pref}{P^{\star}}
\providecommand{\argmax}{\operatorname*{arg\,max}}
\providecommand{\median}{\operatorname{median}}
\providecommand{\MAD}{\operatorname{MAD}}
\providecommand{\suppnote}[1]{\textcolor{red}{[#1]}}

\appendix
\section{Overview}
\label{app:overview}

Period estimation can be formulated as direct regression from a two-channel dm-dt image, where periodicity appears as bands at integer multiples of the period. A network reads the spatial arrangement of these bands to estimate the period, is trained only on synthetic series, is evaluated on real recordings through fold quality, and is applied to four additional domains.

Several questions motivate the supplementary experiments. How is the dm-dt image constructed, and why do periodic series produce bands at integer multiples of the period? Appendices~\ref{app:image}--\ref{app:refine} develop the representation, describe the training data and network, and give the statistical procedure that refines the network's estimate. Does the network read the expected bands, rather than relying on shortcuts such as the class of the series? Appendices~\ref{app:reads}, \ref{app:controls}, and \ref{app:classhead} examine this through attribution, deletion, and controlled predictions. How should real recordings be evaluated when no exact period is available? Their reference periods come from periodogram peaks, so agreement measures consistency with that search, while fold quality provides the primary evaluation. Appendices~\ref{app:data} and \ref{app:protocol}--\ref{app:learned}, together with Appendix~\ref{app:decoding}, describe the protocol and results. How far does the same approach carry beyond stellar recordings? Appendices~\ref{app:video}--\ref{app:kepler} examine video repetition counting, tide gauges, circadian gene expression, and a second stellar survey.

The model configuration and refinement thresholds were fixed on synthetic validation data, and no choices used real recordings. Reported numbers are three-seed means with expectation decoding unless stated otherwise.

\section{The dm-dt image}
\label{app:image}

This appendix extends Section~3 by explaining why periodic series produce bands in the dm-dt image and how to construct both input channels described in Section~5.2.

\begin{algorithm}[t]
\caption{Building the input image}
\label{alg:build-image}
\begin{algorithmic}[1]
\Require Observation times $(t_1,\ldots,t_N)$ and values $(m_1,\ldots,m_N)$
\Ensure Two-channel image $X=[H^0,H^1]$
\State Shift all times by $t_1$
\State Robustly standardise the values as in Section~3
\State Initialise pair counts and wavelet-weight accumulators
\State Resample the standardised series onto the grid of Eq.~\eqref{eq:grid}
\State Subtract the mean of the resampled series
\State Compute the Morlet power at the 64 scales, Eqs.~\eqref{eq:psi}--\eqref{eq:scales}
\ForAll{pairs $(i<j)$}
\State Compute the time and value differences for the pair
\State Assign the pair to its lag and value-difference bins
\State Accumulate its count as in Section~3
\State Select the pair's scale, Eq.~\eqref{eq:pairweight}
\State Average the power at its two times, Eq.~\eqref{eq:pairweight}
\State Accumulate this weight in the pair's image bin
\EndFor
\State Construct $H^0$ using the count and density equations in Section~3
\State Construct $H^1$ by Eq.~\eqref{eq:h1}
\State \Return $X=[H^0,H^1]$
\end{algorithmic}
\end{algorithm}

\subsection{Why the bands form}

Consider a standardised series
\[
m(t)=A\,g(t)+e(t),
\]
where $g$ has period $P$, zero mean, unit variance, and autocorrelation $R_g$, while $e$ is white noise with variance $\sigma^2$. For a positive time separation $\Delta t$, the expected squared difference is
\begin{equation}
\mathbb{E}\!\left[\Delta m^2\mid\Delta t\right] = 2\sigma^2+2A^2\left(1-R_g(\Delta t)\right).
\label{eq:bands}
\end{equation}
At every integer multiple $kP$, the signal returns to the same phase and $R_g(kP)=1$, so the expected squared difference reaches the noise floor $2\sigma^2$. These contractions appear as bands at lags $P,2P,3P,\ldots$ Each image column retains the full distribution of value differences at its lag, rather than only the variance summarized by Equation~\ref{eq:bands}.

\subsection{The lag axis}

A linear lag axis cannot span almost four decades, from $0.007$ d to $27$ d, with equal relative precision. Resolving the shortest-period bands requires about 58{,}000 columns, while 128 linear columns are $0.21$ d wide and merge the first bands of any shorter period. The band pattern also stretches as the period grows.

We therefore use 128 logarithmic columns, each spanning a factor of $1.067$ of its own lag and giving every period the same $6.7\%$ relative precision. Since $\log \Delta t_k = \log k + \log P$ (Section~3), changing the period translates the entire texture without stretching it. The period is the position of the texture along the axis. Convolutions and attention share operations across positions, so the network recognises the same texture wherever it appears and reads the period from its position. The columns bin observed time differences, not period hypotheses, separations below $0.007$ d fall into the first column, and times are shifted so that the first observation is at zero.

\subsection{The wavelet channel}

In the density channel $H^0$, pair counts grow steeply with lag, leaving periodic bands faint against the growing mass of pairs whose phases do not line up. The wavelet channel $H^1$ weights each pair by the oscillation strength at its two observation times and at the scale set by its lag. Each cell stores the mean weight, not the sum (Section~5.2).

$H^1$ is not a periodogram. It has no frequency axis and shares the lag and value-difference grid of $H^0$. Its 64 scales form a fixed filter bank applied once per series, with no scale ranking, peak selection or period estimate. Both channels together give the lowest synthetic MAE in $\log_{10}P$, $0.0168$ against $0.0199$ for density alone (Table~\ref{tab:abl}). Density alone still reaches $0.937$ synthetic accuracy and a $0.655$ fold win, showing that the period is learned from image structure. The wavelet channel alone reaches $0.934$ synthetic accuracy and a $0.566$ fold win, against $0.909$ and $0.538$ for periodogram tokens under identical supervision (Table~\ref{tab:abl}).

We construct $H^1$ by resampling the series onto a uniform time grid, computing its wavelet power across the fixed scale bank, and assigning each pair the power at the scale corresponding to its lag.

\paragraph{Resampling.} The standardised values $\tilde m_i$ (Section~3) are linearly interpolated onto the uniform grid $u_n=t_1+n\delta$ and centred, with step
\begin{equation}
\delta=\max\!\big(\tfrac12\,\median_i\,(t_{i+1}-t_i),\;10^{-4}\,\mathrm{d}\big).
\label{eq:grid}
\end{equation}

\paragraph{Wavelet power.} The analytic Morlet wavelet and its Fourier transform are
\begin{align}
\psi(\eta)&=\pi^{-1/4}\,e^{i\omega_0\eta}\,e^{-\eta^2/2},\nonumber\\
\hat\psi_s(\omega)&=\pi^{-1/4}\sqrt{\tfrac{2\pi s}{\delta}}\;\mathbf{1}[\omega>0]\;e^{-\frac12(s\omega-\omega_0)^2}.
\label{eq:psi}
\end{align}
For the resampled series $x_n$, $n=0,\dots,N_g-1$, the transform at scale $s$ is a convolution, evaluated in the Fourier domain with $\omega_k=2\pi k/(N_g\delta)$,
\begin{align}
W(s,u_n)&=\sqrt{\tfrac{\delta}{s}}\sum_{n'}x_{n'}\,\psi^{*}\!\Big(\frac{u_{n'}-u_n}{s}\Big)\nonumber\\
&=\frac{1}{N_g}\sum_{k}\hat x_k\,\hat\psi_s(\omega_k)\,e^{i\omega_k u_n},
\label{eq:morlet}
\end{align}
and its power is $w(s,u_n)=\lvert W(s,u_n)\rvert^2$ \citep{torrence1998}. One fast Fourier transform of $x_n$ serves all scales.

\paragraph{Scale bank.} The $L=64$ scales have equivalent periods log-spaced over the lag axis,
\begin{align}
P_\ell&=P_{\mathrm{lo}}\Big(\frac{P_{\mathrm{hi}}}{P_{\mathrm{lo}}}\Big)^{\frac{\ell-1}{L-1}},\qquad \ell=1,\dots,L,\nonumber\\
s_\ell&=\frac{P_\ell\,\big(\omega_0+\sqrt{2+\omega_0^2}\big)}{4\pi},
\label{eq:scales}
\end{align}
where the second line is the period of peak response of a Morlet wavelet at scale $s_\ell$ \citep{torrence1998}.

\paragraph{Pair weights.} A pair $(i,j)$ reads the bank at the scale set by its own lag, and at the grid points of its two times,
\begin{align}
\ell_{ij}&=\min\big\{\ell : P_\ell\ge\operatorname{clip}(\Delta t_{ij},P_1,P_L)\big\},\nonumber\\
n(t)&=\Big\lfloor\frac{t-t_1}{\delta}\Big\rfloor,\nonumber\\
w_{ij}&=\tfrac12\Big[w\big(s_{\ell_{ij}},u_{n(t_i)}\big)+w\big(s_{\ell_{ij}},u_{n(t_j)}\big)\Big].
\label{eq:pairweight}
\end{align}

\paragraph{Aggregation.} With $n_{ab}$ the pair count of cell $b_{ab}$ (Section~3), the channel is the count-corrected cell mean, contrast-adjusted by $\gamma$ and normalised to unit mass,
\begin{equation}
H^1_{ab}=\frac{(\bar H_{ab})^{\gamma}}{\sum_{a',b'}(\bar H_{a'b'})^{\gamma}},\qquad
\bar H_{ab}=\frac{\sum_{(i,j)\mapsto b_{ab}}w_{ij}}{n_{ab}+1}.
\label{eq:h1}
\end{equation}

\begin{table}[!htbp]
\centering
\small
\begin{tabular}{@{}ll@{}}
\toprule
Setting & Value \\
\midrule
Wavelet & analytic Morlet, $\omega_0=6$ \\
Scales & $L=64$, Eq.~\eqref{eq:scales} \\
Period range & $\max(0.0075\,\mathrm{d},2\delta)$ to $27$\,d \\
Grid step $\delta$ & Eq.~\eqref{eq:grid} \\
Exponent $\gamma$ & $0.5175$, searched over $[0.2,1.0]$ \\
\bottomrule
\end{tabular}
\caption{Wavelet-channel settings. The exponent was selected on synthetic validation data (Appendix~\ref{app:network}).}
\label{tab:wavelet}
\end{table}

\subsection{Cost}

Both channels use one wavelet transform and one pass over all $N(N-1)/2$ observation pairs, without subsampling. At the median recording length of 15,925 points, this gives $1.27\times10^8$ pairs. On one RTX 6000 Ada GPU, the median processing time over 300 real recordings is 14 ms per recording for both channels. The wavelet transform takes 3.4 ms, the pair pass takes 9.6 ms, and preparation takes 0.5 ms, while constructing $H^0$ alone takes 10 ms.

\section{Data}
\label{app:data}

Period estimation from irregularly sampled series is underexplored compared with regular sampling. Gaps, heterogeneous noise and limited coverage obscure periodic structure, while estimates must remain precise across a wide period range. The Transiting Exoplanet Survey Satellite (TESS) \citep{ricker2015} provides a testbed with recordings spanning about $27$ days, periods from minutes to weeks, and variability ranging from smooth pulsations to sharp eclipses and cycles that change shape between repetitions. Synthetic and real data come from the same instrument. The synthetic corpus \citep{dataset2026} provides exact periods with realistic shapes, sampling and noise, while a published catalogue \citep{gao2025} provides reference periods and classes for $68{,}990$ real recordings. This combination supports exact training supervision and evaluation on real observations, establishing a testbed for learned period estimation under irregular sampling beyond astronomy.

Real labels come from a search method, so training on them would teach the network to reproduce that method. Instead, each synthetic series combines three label-stripped components from real recordings. A template provides one cycle with its period divided out, a sampling window provides observation times, gaps and noise, and a period is drawn independently from a per-class distribution. Every series therefore has an exact period while retaining real shapes, sampling and noise. The generator also calibrates the difficulty of each class against real recordings \citep{dataset2026}. The corpus contains $150{,}000$ series, with $15{,}000$ per class across ten classes, split by template into $120{,}240$ training, $15{,}018$ validation and $14{,}742$ test series.

Each source recording is folded at a refined reference period before template extraction. In the original generator, the refinement window could reach toward zero frequency, where the folding score favours long trial periods. The refined period could therefore become two, three or four times the true period, producing multi-cycle templates whose shapes no longer match their assigned periods. This affected $26.7\%$ of templates, and $25.6\%$ of folds contained fewer than $2.5$ cycles. We confine the window to within a third of the reference frequency, keeping the refined period between $0.75$ and $1.5$ times the reference, and require a minimum number of cycles per fold. Both shares fall to $0\%$, leaving every template with exactly one cycle matching its assigned period.

The real evaluation uses a hold-out of $6{,}753$ recordings. The generator uses real recordings for both components, namely templates and sampling windows, and per-class statistics, including period distributions, amplitude-period relations and calibration targets. Excluding the hold-out only from the components would still let it shape these statistics. We therefore exclude it from every stage that reads real recordings, including characterisation, calibration and resynthesis. No synthetic series or generation statistic depends on a held-out recording.

Each reference period is the highest periodogram peak of its recording, refined within $1\%$ \citep{gao2025}, and therefore carries the harmonic selected by the search. On the $14{,}742$ synthetic test series with exact periods, the highest peak selects the true period for $59.9\%$, half the period for $29.4\%$, another multiple for $1.1\%$, and lies away from any harmonic for $9.6\%$. Agreement with the reference therefore rewards reproducing the search, including its harmonic choice. We instead evaluate real recordings by fold quality and count a fold win only when the estimate lies on a reference harmonic (Appendix~\ref{app:protocol}).
\section{Network and training}
\label{app:network}

This appendix gives the network and training details behind Section~5, with Table~\ref{tab:network} listing every setting and the range searched. The network involves many interacting choices, from backbone size and loss weights to the learning-rate schedule and the wavelet exponent ($\gamma$). Fixing these by hand would allow the designer's judgement to shape the result, while real recordings cannot guide selection because they have no exact periods. We therefore optimise all settings jointly using one automated search \citep{akiba2019}, with validation error in log period as the single objective. Of $111$ trials, $109$ complete. The first $32$ trials are random, and the remaining trials are guided by the tree-structured Parzen estimator. Each trial runs to its full length without pruning or early stopping because gains appear late in training, with the best checkpoint of the headline model occurring at epoch $100$ of $140$. The search uses $161$ GPU-hours across two GPUs, and its results show that performance does not depend on a single lucky configuration, with half of the configurations within $9\%$ and a quarter within $6\%$ of the best trial's error. A functional analysis of variance ranks the learning rate ($0.24$), supervised-contrastive temperature ($0.19$), token width ($0.12$) and wavelet exponent ($\gamma$, $0.11$) as the four leading factors, together accounting for two thirds of the explained variation.

A single training run can depend on a favourable initialization or the epoch at which training stops, so we measure reproducibility across seeds and select the stopping point using validation data alone. Each seed is trained for 140 epochs using the settings in Table~\ref{tab:network}, with validation error measured every 5 epochs and the checkpoint with the lowest error retained. A training run takes between 2.2 and 2.6 hours on a single RTX 6000 Ada GPU, bringing the total cost for all three seeds to about seven GPU-hours. The three seeds achieve synthetic test errors in log period of 0.0161, 0.0174 and 0.0169, with a mean of 0.0168, and accuracy within 10\% of 0.943, 0.941 and 0.942, respectively. The agreement rates differ by only 0.2 percentage points across seeds, demonstrating reproducible optimisation at a cost that allows any seed to be retrained in under three hours.

\begin{table}[!htbp]
\centering
\footnotesize
\setlength{\tabcolsep}{4pt}
\begin{tabular}{@{}lll@{}}
\toprule
Setting & Value & Searched over \\
\midrule
\multicolumn{3}{@{}l}{\emph{Input and backbone}} \\
Input image & $2\times64\times128$ & -- \\
Stem channels & 64 & 16, 32, 64 \\
Patch, tokens & $4\times8$, 256 & -- \\
Token width & 256 & 192, 256, 320, 384 \\
Transformer blocks & 8 & 4, 6, 8 \\
Attention heads & 8 & 4, 8 \\
Feed-forward ratio & 4 & 2, 3, 4 \\
Drop path & 0.225 & 0--0.4 \\
Wavelet exponent $\gamma$ & 0.5175 & 0.2--1.0 \\
Parameters & 7,035,054 & -- \\
\midrule
\multicolumn{3}{@{}l}{\emph{Head and losses}} \\
Period bins $K$ & 224 & 160, 192, 224, 256 \\
Target width (bins) & 2.39 & 1--3.5 \\
$\lambda_{\mathrm{period}}$ & 1.0 & -- \\
$\lambda_{\mathrm{con}}$ & 0.117 & 0--0.4 \\
$\lambda_{\mathrm{cls}}$ & 0.215 & 0--0.5 \\
SupCon temperature & 0.072 & 0.03--0.3 (log) \\
SupCon projection & 64 & 64, 128, 256 \\
Label smoothing & 0.102 & 0--0.15 \\
\midrule
\multicolumn{3}{@{}l}{\emph{Optimisation}} \\
Optimiser & AdamW, $\beta_1=0.9$ & -- \\
$\beta_2$ & 0.99 & 0.99, 0.995, 0.999 \\
Learning rate & $1.03\times10^{-3}$ & $2\times10^{-4}$--$4\times10^{-3}$ (log) \\
Weight decay & 0.017 & 0.001--0.2 (log) \\
Warm-up epochs & 5 & 3--10 \\
Schedule & warm restarts & cosine, warm restarts \\
Restart period $T_0$ & 33 epochs & 20, 33, 50 \\
Restart multiplier & 1 & 1, 2 \\
Minimum rate & $2.2\times10^{-6}$ & $10^{-6}$--$10^{-4}$ (log) \\
Epochs & 140 & 100--150 \\
Batch size & 512 & 512, 1024 \\
Gradient clip & 5 & 0.5, 1, 2, 5 \\
Precision & mixed & -- \\
\bottomrule
\end{tabular}
\caption{Network and training settings of the headline model. Every searched value was selected on synthetic validation data. A dash marks a setting fixed by the image or the design.}
\label{tab:network}
\end{table}

\section{Statistical refinement}
\label{app:refine}

A clean fold requires the accumulated phase error across the recording to stay below about $0.1$ to $0.2$ cycle, so the required precision increases with the number of cycles. Over $27$ days, a $1$-day period spans $27$ cycles and tolerates a relative error of $3.7\times10^{-3}$, while a $0.05$-day period spans $540$ cycles and tolerates only $1.9\times10^{-4}$. This precision matters for the hold-out, where $11.3\%$ of the $6{,}753$ recordings have reference periods below $0.1$ day and $21.6\%$ below $0.5$ day.

The network achieves a median relative error of $3.3\times10^{-3}$, about $20$ times finer than one $6.7\%$-wide lag column. Yet a $0.1$-day period can still drift by $0.89$ cycle over the recording, so the final refinement must use the raw series. The second stage raises the share of synthetic test folds with less than $0.1$ cycle of drift from $0.425$ to $0.862$ and reduces the median drift from $0.13$ to $0.011$ cycle. It also addresses harmonic errors, which account for $37.7\%$ of the network's misses, mostly at half or double the true period. The parameter-free second stage introduced in Section~6 therefore has two steps, selecting among period multiples and refining precision. All numbers are from the headline model.

Scoring folds at each candidate would reintroduce a search over trial periods, and a fold statistic cannot distinguish a period from its double. Instead, we fit one Fourier series at $1/(2P_0)$ with up to $48$ harmonics. Each period $2P_0/m$ uses every $m$-th harmonic, making the five rungs nested column subsets of the same design, so one weighted solve gives the residual for every rung. Period selection becomes a test between nested models rather than a search. Shorter periods are accepted when the omitted harmonics carry little signal, and longer periods when the added harmonics carry a large share. In either direction, an F test on the dropped harmonics must agree. No step of the second stage computes the fold statistic, which serves only for evaluation.

Let the recording be $(t_i,y_i,w_i)_{i=1}^{N}$ with weights $w_i\propto1/\sigma_i^2$. The test fits one Fourier series at the base frequency $f_b=1/(2P_0)$,
\begin{equation}
y(t)\approx c_0+\sum_{j=1}^{J}\big(a_j\cos2\pi jf_bt+b_j\sin2\pi jf_bt\big),
\label{eq:rungfourier}
\end{equation}
with $J=48$ unless the median sampling interval requires fewer. A period $2P_0/m$ repeats at every $m$-th harmonic of $f_b$, so its model keeps only the harmonics $j\in\{m,2m,3m,\dots\}$. The five rungs are
\begin{equation}
P_m=\frac{2P_0}{m},\qquad m\in\{1,2,4,6,8\},
\label{eq:rungs}
\end{equation}
which gives $2P_0$, $P_0$, $P_0/2$, $P_0/3$ and $P_0/4$. A finer rung keeps a subset of the harmonics of a coarser one, so all five rungs are nested column subsets of one design matrix $X$.

One weighted system serves every rung,
\begin{equation}
A=X^\top WX,\qquad b=X^\top Wy,\qquad S=y^\top Wy.
\label{eq:rungsystem}
\end{equation}
Keeping only the $p_m$ columns of rung $m$ gives its residual,
\begin{equation}
\mathrm{RSS}_m=S-b_m^\top A_m^{-1}b_m.
\label{eq:rss}
\end{equation}
The full model $m=1$ sets the noise level and the signal-to-noise ratio,
\begin{equation}
s^2=\frac{\mathrm{RSS}_1}{N-p_1},\qquad
\mathrm{SNR}=\frac{S-\mathrm{RSS}_1-(p_1-1)s^2}{(p_1-1)s^2}.
\label{eq:snr}
\end{equation}

For a finer rung $m'$ nested in a coarser rung $m$, two scores compare the fits. The first is the share of noise-corrected signal power that the finer rung fails to explain,
\begin{equation}
\ell(m'|m)=\frac{\mathrm{RSS}_{m'}-\mathrm{RSS}_m-(p_m-p_{m'})s^2}{\max\big(S-\mathrm{RSS}_m-(p_m-1)s^2,\ 10^{-3}S\big)}.
\label{eq:rungloss}
\end{equation}
The second is the F statistic of the harmonics that the finer rung drops,
\begin{equation}
F(m'|m)=\frac{(\mathrm{RSS}_{m'}-\mathrm{RSS}_m)/(p_m-p_{m'})}{s^2}.
\label{eq:rungF}
\end{equation}
The test moves the period only when the signal is clear and both scores agree, that is, when all three conditions of a line hold,
\begin{equation}
\begin{aligned}
&\text{up to }2P_0\text{ if}\\
&\qquad\mathrm{SNR}>\eta,\quad \ell(2|1)>\tau_{\uparrow},\quad F(2|1)\ge F_{\uparrow},\\[2pt]
&\text{down to }P_0/k\text{ if}\\
&\qquad\mathrm{SNR}>\eta,\quad \ell(2k|2)<\tau_{\downarrow},\quad F(2k|2)<F_{\downarrow}.
\end{aligned}
\label{eq:rungrule}
\end{equation}
Among the admissible downward moves the shortest period is taken. The rung $P_0/4$ also requires $P_0/2$ to pass, and when $P_0/2$ and $P_0/3$ both pass, the one with the smaller $\ell$ is kept. The frozen thresholds are
\begin{equation}
\tau_{\uparrow}=0.5,\quad F_{\uparrow}=100,\quad \tau_{\downarrow}=0.25,\quad F_{\downarrow}=1.5,\quad \eta=1.
\label{eq:rungthresh}
\end{equation}

The harmonic test must preserve correct estimates before repairing incorrect ones, since the network is already within $10\%$ of the true period for $94\%$ of synthetic series. On the validation split, we replace each first-stage period with $k$ times the true period, $k\in\{\tfrac12,1,2,3,4\}$, and evaluate $3{,}780$ threshold settings. Among the $234$ that preserve at least $97\%$ of correct periods, we select the one restoring the most wrong periods, weighting each multiple equally. The thresholds are frozen before the test split or any real recording is processed. On the test split, the rule preserves $0.971$ of correct periods against $0.973$ on validation, with restoration rates for each multiple within $2.4$ percentage points of validation (Table~\ref{tab:rung}). Of the wrong periods it moves, $93.1\%$ land on the true period. The pulsating types gain most, with periods replaced by twice the truth restored for $0.99$, $0.91$, $0.90$ and $0.77$ of pulsating types 5, 3, 4 and 2. When the evidence is unclear, the rule leaves the estimate unchanged.

\begin{table}[!htbp]
\centering
\footnotesize
\begin{tabular}{@{}lccccc@{}}
\toprule
First-stage period & $\Pref/2$ & $\Pref$ & $2\Pref$ & $3\Pref$ & $4\Pref$ \\
\midrule
Validation & 0.529 & 0.973 & 0.533 & 0.519 & 0.440 \\
Test & 0.512 & 0.971 & 0.545 & 0.500 & 0.464 \\
\bottomrule
\end{tabular}
\caption{The frozen harmonic test on synthetic series whose first-stage period is replaced by $k\Pref$. Each entry is the share within $10\%$ of $\Pref$ after the test. For $k=1$ it is the share of correct periods kept. Test values stay within $2.4$ points of validation.}
\label{tab:rung}
\end{table}

Refining over the full recording can jump to a neighbouring cycle count once the phase error exceeds about a quarter cycle. We therefore start with the first sixteenth of the recording, double the fitted stretch up to half, and then take $30$ final steps on the full recording. At each frequency, the amplitudes of an eight-harmonic Fourier fit are solved exactly, leaving only the frequency to refine. Each step limits the phase displacement to a quarter cycle over the current stretch and is accepted only if the misfit does not increase. The error that makes a $0.1$-day period drift $0.89$ cycle over the full recording drifts only $0.056$ cycle over the first sixteenth, placing the optimisation inside its convergence region (Algorithm~\ref{alg:polish}). On synthetic test series, the share within $0.1\%$ of the true period rises from $0.180$ to $0.680$, while the lower-quartile relative error falls $48$-fold, from $1.3\times10^{-3}$ to $2.8\times10^{-5}$, and the median falls $13$-fold, from $3.3\times10^{-3}$ to $2.6\times10^{-4}$, with accuracy within $10\%$ unchanged at $0.942$ and $0.944$.

For a frequency $\nu$, the polish fits $K=8$ harmonics,
\begin{equation}
f_\nu(t)=c_0+\sum_{k=1}^{K}\big(a_k\cos2\pi k\nu t+b_k\sin2\pi k\nu t\big).
\label{eq:polishfit}
\end{equation}
The amplitudes are solved by weighted least squares at each $\nu$, so the misfit depends on the frequency alone,
\begin{equation}
\chi^2(\nu)=\sum_{i=1}^{N}w_i\big(y_i-f_\nu(t_i)\big)^2.
\label{eq:chi2}
\end{equation}
Gauss--Newton \citep{nocedal2006} uses the residual $r_i=y_i-f_\nu(t_i)$ and the derivative of the fit with respect to $\nu$,
\begin{equation}
g_i=\sum_{k=1}^{K}2\pi k\,t_i\big(b_k\cos2\pi k\nu t_i-a_k\sin2\pi k\nu t_i\big).
\label{eq:gnderiv}
\end{equation}
Each step is clipped to a trust region,
\begin{equation}
\delta\nu=\operatorname{clip}\Big(\frac{\sum_iw_ir_ig_i}{\sum_iw_ig_i^2},\ \pm\frac{1}{4T_s}\Big),
\label{eq:gn}
\end{equation}
which limits the phase drift over the current span $T_s$ to a quarter cycle (Algorithm~\ref{alg:polish}).

\begin{algorithm}[t]
\caption{Second stage for one recording.}
\label{alg:polish}
\begin{algorithmic}[1]
\Require period $P_0$, recording $(t_i,y_i,w_i)$ of span $T$
\Ensure refined period $P$
\State $P\gets$ \Call{HarmonicTest}{$P_0$} \Comment{Eqs.~\eqref{eq:rungs}--\eqref{eq:rungthresh}}
\State $\nu\gets1/P$
\For{$T_s=T/16,\ T/8,\ T/4,\ T/2$}
  \If{$\nu T_s\ge3$} \Comment{at least three cycles}
    \State $\nu\gets$ \Call{Polish}{$\nu,\,T_s,\,8$}
  \EndIf
\EndFor
\State $\nu\gets$ \Call{Polish}{$\nu,\,T,\,30$}
\State \Return $P=1/\nu$
\Statex
\Function{Polish}{$\nu,\,T_s,\,n$} \Comment{points with $t_i\le T_s$}
  \For{$n$ steps}
    \State $\delta\nu\gets$ Eq.~\eqref{eq:gn} with trust $1/(4T_s)$
    \If{$\chi^2(\nu+\delta\nu)\le\chi^2(\nu)$}
      \State $\nu\gets\nu+\delta\nu$
    \EndIf
  \EndFor
  \State \Return $\nu$
\EndFunction
\end{algorithmic}
\end{algorithm}

\section{What the network reads}
\label{app:reads}

\begin{table*}[t]
\centering
\footnotesize
\setlength{\tabcolsep}{5pt}
\begin{tabular*}{0.485\textwidth}[t]{@{}l@{\extracolsep{\fill}}cccc@{}}
\toprule
& Seed 42 & Seed 0 & Seed 1 & Mean \\
\midrule
\multicolumn{5}{@{}l}{\emph{Attribution lift, synthetic}} \\
Bands $kP$ & 2.09 & 2.23 & 2.20 & \textbf{2.17} \\
Shifted $0.77kP$ & 1.86 & 1.77 & 1.81 & 1.81 \\
Shifted $1.29kP$ & 1.04 & 1.12 & 1.04 & 1.07 \\
Halfway & 1.06 & 1.10 & 1.05 & 1.07 \\
Random weights & 1.61 & 1.62 & 1.63 & 1.62 \\
\midrule
\multicolumn{5}{@{}l}{\emph{Series whose band lift exceeds the control (\%)}} \\
vs $0.77kP$ & 62.0 & 72.5 & 66.5 & 67.0 \\
vs $1.29kP$ & 90.5 & 91.1 & 90.6 & 90.7 \\
vs halfway & 85.7 & 86.8 & 86.0 & 86.2 \\
vs random weights & 61.0 & 65.1 & 62.6 & 62.9 \\
\midrule
\multicolumn{5}{@{}l}{\emph{Attribution lift at the exact column, synthetic}} \\
Bands $kP$ & 2.19 & 2.45 & 2.30 & \textbf{2.31} \\
Shifted $0.77kP$ & 1.86 & 1.76 & 1.80 & 1.81 \\
Shifted $1.29kP$ & 1.02 & 1.11 & 1.02 & 1.05 \\
Halfway & 1.11 & 1.15 & 1.09 & 1.12 \\
Random weights & 1.70 & 1.71 & 1.71 & 1.71 \\
\midrule
\multicolumn{5}{@{}l}{\emph{Deletion drop (nats), synthetic}} \\
Bands & 1.17 & 1.12 & 1.27 & \textbf{1.19} \\
Halfway & 0.56 & 0.42 & 0.60 & 0.53 \\
Random columns & 0.57 & 0.62 & 0.51 & 0.57 \\
\midrule
\multicolumn{5}{@{}l}{\emph{Deletion drop (nats), real hold-out}} \\
Bands & 1.10 & 1.26 & 1.27 & \textbf{1.21} \\
Halfway & 0.38 & 0.31 & 0.32 & 0.33 \\
Random columns & 0.90 & 0.79 & 0.89 & 0.86 \\
\bottomrule
\end{tabular*}\hfill
\begin{tabular*}{0.485\textwidth}[t]{@{}l@{\extracolsep{\fill}}cccc@{}}
\toprule
& Seed 42 & Seed 0 & Seed 1 & Mean \\
\midrule
\multicolumn{5}{@{}l}{\emph{Deletion drop (nats), first two multiples only}} \\
Bands, synthetic & 0.77 & 1.04 & 0.98 & \textbf{0.93} \\
Halfway, synthetic & 0.56 & 0.44 & 0.64 & 0.55 \\
Bands, real & 1.01 & 1.18 & 1.15 & \textbf{1.11} \\
Halfway, real & 0.38 & 0.31 & 0.32 & 0.34 \\
\multicolumn{5}{@{}l}{\emph{Series whose band drop exceeds halfway, first two multiples (\%)}} \\
Synthetic & 77.9 & 81.3 & 78.6 & 79.3 \\
Real & 77.2 & 73.8 & 77.7 & 76.2 \\
\midrule
\multicolumn{5}{@{}l}{\emph{Accuracy within 10\% after deletion, synthetic}} \\
Bands & 0.750 & 0.774 & 0.736 & \textbf{0.753} \\
Halfway & 0.907 & 0.926 & 0.905 & 0.913 \\
Random columns & 0.877 & 0.891 & 0.897 & 0.888 \\
\midrule
\multicolumn{5}{@{}l}{\emph{Accuracy within 10\% after deletion, real hold-out}} \\
Bands & 0.719 & 0.693 & 0.678 & \textbf{0.697} \\
Halfway & 0.899 & 0.906 & 0.901 & 0.902 \\
Random columns & 0.790 & 0.813 & 0.797 & 0.800 \\
\midrule
\multicolumn{5}{@{}l}{\emph{Probe $R^2$ for $\log_{10}P$, synthetic}} \\
$\mathrm{[PERIOD]}$, block 1 & 0.950 & 0.932 & 0.937 & 0.940 \\
$\mathrm{[PERIOD]}$, block 2 & 0.951 & 0.946 & 0.940 & 0.946 \\
$\mathrm{[PERIOD]}$, block 3 & 0.950 & 0.953 & 0.949 & 0.951 \\
$\mathrm{[PERIOD]}$, block 4 & 0.951 & 0.961 & 0.955 & 0.956 \\
$\mathrm{[PERIOD]}$, block 5 & 0.956 & 0.964 & 0.961 & 0.960 \\
$\mathrm{[PERIOD]}$, block 6 & 0.963 & 0.970 & 0.970 & 0.968 \\
$\mathrm{[PERIOD]}$, block 7 & 0.971 & 0.977 & 0.979 & 0.976 \\
$\mathrm{[PERIOD]}$, block 8 & 0.976 & 0.983 & 0.983 & \textbf{0.981} \\
$\mathrm{[CLS]}$, block 8 & 0.943 & 0.938 & 0.946 & 0.943 \\
Mean patch, block 8 & 0.925 & 0.947 & 0.948 & 0.940 \\
\bottomrule
\end{tabular*}
\caption{Per-seed values behind Section~7. Each seed uses $3{,}000$ correctly predicted synthetic test series and its correctly predicted hold-out recordings that the reference period folds ($2{,}820$ to $2{,}949$). Accuracy after deletion starts from $1$, since every series in the set is predicted correctly.}
\label{tab:reads}
\end{table*}

Attribution maps are difficult to assess because the pixels that should contribute to a prediction are rarely known, and visual plausibility does not establish that the network uses the highlighted regions. Two effects can also inflate attribution independently of periodicity. A zero baseline assigns importance to columns with many observation pairs simply because they contain more counts, while the architecture may favour particular image regions even before training. We address these effects using the known period to identify the expected bands at $kP$ and a shuffled-value baseline that preserves the observation times and sampling pattern while removing periodic structure. We then use four controls to test what drives the attribution. Positions at $0.77kP$ and $1.29kP$, approximately four columns from the expected bands, test whether attribution is concentrated at the correct lag positions, while halfway positions test whether it follows the periodic band structure rather than proximity alone. Finally, a randomly initialised network measures the attribution induced by the architecture without training. All sets, thresholds and samples are fixed before computing attribution, and each seed is evaluated on $3{,}000$ correctly predicted synthetic series and about $2{,}900$ real hold-out recordings (Table~\ref{tab:reads}).

Let $c(\Delta t)\in\{0,\dots,127\}$ be the lag column containing $\Delta t$, on the $129$ log-spaced edges over $[0.007,27]$\,d. For a series with true period $P$, the bands lie at $kP$ for $k=1,\dots,k_{\max}$ with $k_{\max}=\min(3,\lfloor27/P\rfloor)$. Each target position contributes its column and both neighbours,
\begin{equation}
\mathcal{N}(x)=\{c(x)-1,\ c(x),\ c(x)+1\}.
\label{eq:nbhd}
\end{equation}
The band set and the halfway set are
\begin{equation}
\begin{aligned}
\mathcal{B}&=\textstyle\bigcup_{k=1}^{k_{\max}}\mathcal{N}(kP)\setminus\mathcal{H}_0,\\
\mathcal{H}&=\mathcal{H}_0\setminus\textstyle\bigcup_{k=1}^{k_{\max}}\mathcal{N}(kP),\qquad
\mathcal{H}_0=\textstyle\bigcup_{k=1}^{2}\mathcal{N}\big((k+\tfrac12)P\big),
\end{aligned}
\label{eq:bandsets}
\end{equation}
so a column shared by both is dropped from both. The shifted sets $\mathcal{S}_\alpha=\bigcup_{k}\mathcal{N}(\alpha kP)$ use $\alpha=0.77$ and $\alpha=1.29$, about $\pm0.11$ in $\log_{10}$ lag. On average $\mathcal{B}$ holds $8.7$ of the $128$ columns.

The attribution target is the log-probability of the true period bin $b^\star$ and its two neighbours on each side,
\begin{equation}
s(x)=\log\sum_{|b-b^\star|\le2}\operatorname{softmax}\big(z(x)\big)_b .
\label{eq:igtarget}
\end{equation}
The baseline $x^0$ is the image of the same series with its values permuted over its own times, which keeps the sampling pattern and removes the periodicity. Integrated gradients \citep{sundararajan2017} with $32$ midpoint steps give
\begin{equation}
A=(x-x^0)\odot\frac{1}{32}\sum_{i=0}^{31}\nabla_x s\Big(x^0+\tfrac{i+1/2}{32}\,(x-x^0)\Big),
\label{eq:ig}
\end{equation}
and the column profile sums $\lvert A\rvert$ over both channels and all $64$ rows,
\begin{equation}
p_j=\sum_{\text{channel},\,\text{row}}\lvert A_{\cdot,\cdot,j}\rvert,\qquad
\mathrm{Lift}(\mathcal{S})=\frac{\sum_{j\in\mathcal{S}}p_j\big/\sum_{j}p_j}{\lvert\mathcal{S}\rvert/128}.
\label{eq:lift}
\end{equation}
The random-weight control applies Eq.~\eqref{eq:lift} with the true band set to the same architecture at initialisation \citep{adebayo2018}.

Deletion replaces the columns of a set $\mathcal{S}$ in both channels with the same columns of the baseline image, giving $x_{\setminus\mathcal{S}}$, and measures the drop in the log-probability of the true bin,
\begin{equation}
\Delta(\mathcal{S})=\log p_{b^\star}(x)-\log p_{b^\star}(x_{\setminus\mathcal{S}}).
\label{eq:deletion}
\end{equation}
The random set draws $\lvert\mathcal{B}\rvert$ columns outside $\mathcal{B}$, averaged over $10$ draws. The probe fits a ridge regression from the $\mathrm{[PERIOD]}$ token after each block to $\log_{10}P$, with five folds grouped by template so that no template is shared between fitting and scoring.

Attribution identifies where the network's gradient is largest, but does not establish whether those columns are necessary for correct period prediction. We therefore measure the change in accuracy within $10\%$ after deletion, restricting evaluation to series predicted correctly before deletion. The original band set averages $8.7$ columns against $5.8$ for the halfway set, so we also restrict the bands to the first two multiples to match the deletion-set sizes at about six columns each. On synthetic series, band deletion reduces accuracy to $0.753$, compared with $0.913$ for halfway deletion and $0.888$ for random deletion. On real hold-out recordings, it reduces accuracy to $0.697$, compared with $0.902$ and $0.800$, respectively, with corresponding log-probability drops of $1.21$, $0.33$ and $0.86$ nats. With matched set sizes, band deletion still lowers the log-probability more than halfway deletion for $78\%$ to $81\%$ of synthetic series across all seeds. Finally, measuring lift on the exact band column gives $2.31$, compared with $1.81$, $1.05$, $1.12$ and $1.71$ for the four controls, confirming that the attribution result does not depend on the three-column neighbourhood.

\section{Evaluation protocol}
\label{app:protocol}

The reference period provides no exact measure of correctness on real recordings because it is itself the output of a search. On synthetic series with known periods, the periodogram selects half the true period for $29.4\%$ of cases (Appendix~\ref{app:data}), making agreement with the reference an unreliable measure of period accuracy. We instead compare how tightly each estimate folds the recording. We measure this using the within-bin variance relative to the total variance, with lower values indicating a tighter fold, and average over $96$ bin origins to remove dependence on the placement of the phase bins. We first require the reference period to produce a sufficiently tight fold, retaining $4{,}161$ of the $6{,}753$ hold-out recordings with $\theta<0.7$. An estimate counts as a win only when it lies within $10\%$ of the reference and produces a tighter fold. The following paragraph explains the role of this tolerance.

Let a recording $(t_i,y_i)_{i=1}^{N}$ be folded at a period $P$. Each point takes the phase
\begin{equation}
\phi_i=\frac{t_i\bmod P}{P}.
\label{eq:phase}
\end{equation}
With $N_b=15$ phase bins and a bin origin shifted by $o/(N_bS)$ of a cycle, bin $j$ collects the points
\begin{equation}
\begin{aligned}
&\mathcal{I}_j(o)=\Big\{\,i:\ \big\lfloor N_b\phi_i+o/S\big\rfloor\equiv j\!\!\pmod{N_b}\Big\},\\
&n_j=\lvert\mathcal{I}_j(o)\rvert,\qquad \bar y_j=\frac{1}{n_j}\sum_{i\in\mathcal{I}_j(o)}y_i.
\end{aligned}
\label{eq:bins}
\end{equation}
The phase dispersion statistic \citep{stellingwerf1978} at origin $o$ is the pooled within-bin variance over the total variance,
\begin{equation}
\theta_o(P)=\frac{\sum_{j}\sum_{i\in\mathcal{I}_j(o)}(y_i-\bar y_j)^2\Big/\sum_{j}(n_j-1)}{\frac1N\sum_{i}(y_i-\bar y)^2},
\label{eq:theta}
\end{equation}
where the sums run over bins with $n_j\ge2$. The value depends on where the bin edges fall, so we average over $S=96$ origins, $1{,}440$ bin placements in all,
\begin{equation}
\theta(P)=\frac1S\sum_{o=0}^{S-1}\theta_o(P).
\label{eq:thetaavg}
\end{equation}
A lower $\theta$ is a tighter fold. A recording enters the evaluation only if its reference period folds it,
\begin{equation}
\theta(\Pref)<0.7,
\label{eq:gate}
\end{equation}
which holds for $4{,}161$ of the $6{,}753$ hold-out recordings. For an estimate $\hat P$, the fold win is
\begin{equation}
W(\hat P)=\mathbb{1}\Big[\big\lvert\hat P/\Pref-1\big\rvert\le0.1\Big]\cdot\mathbb{1}\Big[\theta(\hat P)<\theta(\Pref)\Big],
\label{eq:foldwin}
\end{equation}
averaged over the gated recordings.

The fold statistic does not treat all multiples of a period equally. Among the $4{,}161$ recordings that fold at the reference period, folding at twice the reference produces a tighter fold for $1{,}481$ recordings ($35.6\%$), compared with $5.3\%$ at half the reference. Without an additional constraint, an estimator that simply doubled every reference would therefore register a win on $35.6\%$ of recordings without finding any new period. The preference comes from the statistic rather than from errors in the reference, since on synthetic series with exact periods twice the true period folds tighter for $47.3\%$ of quasi-periodic series against $1.9\%$ of strictly periodic ones (Table~\ref{tab:thetabias}). The fold statistic therefore measures precision reliably between estimates on the same period multiple, but cannot by itself distinguish between multiples. Requiring the estimate to lie within $10\%$ of the reference fixes the multiple and makes the fold win a comparison of precision rather than harmonic choice.

\begin{table}[!htbp]
\centering
\footnotesize
\setlength{\tabcolsep}{4pt}
\begin{tabular}{@{}lrccc@{}}
\toprule
Folded at $P$ & $n$ & $P/2$ & $2P$ & $3P$ \\
\midrule
Real, reference period & 4{,}161 & 5.3 & \textbf{35.6} & 24.6 \\
\midrule
Synthetic, true period & 14{,}742 & 16.6 & 11.1 & 10.8 \\
\quad Quasi-periodic (2 classes) & 2{,}997 & 0.2 & \textbf{47.3} & 47.5 \\
\quad Strictly periodic (8 classes) & 11{,}745 & 20.8 & 1.9 & 1.5 \\
\bottomrule
\end{tabular}

\caption{Share of series (\%) folded tighter at a multiple of $P$ than at $P$ itself, with $\theta$ as in Eq.~\eqref{eq:thetaavg}. Real recordings are the $4{,}161$ that the reference folds.}
\label{tab:thetabias}
\end{table}

\section{Results in detail}
\label{app:results}

\begin{table*}[t]
\centering
\footnotesize
\begin{subtable}[b]{0.47\textwidth}
\setlength{\tabcolsep}{3pt}
\begin{tabular*}{\linewidth}{@{}l@{\extracolsep{\fill}}ccccc@{}}
\toprule
Class & Seed 42 & Seed 0 & Seed 1 & Mean & Pgram \\
\midrule
Pulsating, type 1 & 0.973 & 0.969 & 0.966 & 0.969 & 0.971 \\
Pulsating, type 2 & 0.997 & 0.997 & 0.997 & 0.997 & 0.668 \\
Pulsating, type 3 & 0.985 & 0.987 & 0.987 & 0.986 & 1.000 \\
Pulsating, type 4 & 0.995 & 0.995 & 0.992 & 0.994 & 1.000 \\
Pulsating, type 5 & 0.999 & 0.995 & 0.995 & 0.996 & 1.000 \\
Eclipsing, detached & 0.878 & 0.883 & 0.870 & \textbf{0.877} & 0.051 \\
Eclipsing, semi-detached & 0.971 & 0.977 & 0.971 & \textbf{0.973} & 0.000 \\
Eclipsing, contact & 0.942 & 0.949 & 0.945 & \textbf{0.945} & 0.000 \\
Quasi-periodic, type 1 & 0.813 & 0.808 & 0.813 & 0.811 & 0.563 \\
Quasi-periodic, type 2 & 0.872 & 0.881 & 0.881 & 0.878 & 0.770 \\
\midrule
All & 0.942 & 0.943 & 0.941 & 0.942 & 0.599 \\
\bottomrule
\end{tabular*}
\caption{By class.}
\label{tab:perclass}
\end{subtable}\hfill
\begin{subtable}[b]{0.505\textwidth}
\setlength{\tabcolsep}{3pt}
\begin{tabular*}{\linewidth}{@{}l@{\extracolsep{\fill}}rccccc@{}}
\toprule
Period (d) & $n$ & Seed 42 & Seed 0 & Seed 1 & Mean & Pgram \\
\midrule
\multicolumn{7}{@{}l}{\emph{Accuracy within $10\%$}} \\
$<0.1$ & 2{,}057 & 0.997 & 0.995 & 0.997 & 0.996 & 0.750 \\
$0.1$--$0.32$ & 2{,}557 & 0.973 & 0.976 & 0.975 & 0.974 & 0.696 \\
$0.32$--$1$ & 4{,}565 & 0.983 & 0.985 & 0.981 & 0.983 & 0.546 \\
$1$--$3.2$ & 2{,}203 & 0.934 & 0.936 & 0.942 & 0.938 & 0.432 \\
$>3.2$ & 3{,}360 & 0.833 & 0.835 & 0.826 & 0.832 & 0.614 \\
\midrule
\multicolumn{7}{@{}l}{\emph{MAE in $\log_{10}P$}} \\
$<0.1$ & 2{,}057 & 0.0056 & 0.0049 & 0.0044 & 0.0049 & 0.652 \\
$0.1$--$0.32$ & 2{,}557 & 0.0084 & 0.0077 & 0.0081 & 0.0081 & 0.164 \\
$0.32$--$1$ & 4{,}565 & 0.0060 & 0.0057 & 0.0074 & 0.0064 & 0.169 \\
$1$--$3.2$ & 2{,}203 & 0.0217 & 0.0205 & 0.0213 & 0.0212 & 0.235 \\
$>3.2$ & 3{,}360 & 0.0421 & 0.0408 & 0.0435 & 0.0421 & 0.147 \\
\bottomrule
\end{tabular*}
\caption{By true period.}
\label{tab:plen}
\end{subtable}
\caption{Synthetic test results for each seed of the headline model and for a one-term periodogram (Pgram). Each class holds about $1{,}470$ series.}
\label{tab:synthbreak}
\end{table*}

A single accuracy score can conceal differences across classes, so we break down synthetic test performance by class against a one-term periodogram evaluated on the same series (Table~\ref{tab:perclass}). The model achieves $0.942\pm0.001$ accuracy within $10\%$. Its largest gains occur on the three eclipsing classes, where it reaches $0.877\pm0.005$, $0.973\pm0.003$ and $0.945\pm0.003$, against $0.051$, $0.000$ and $0.000$ for the periodogram. The periodogram selects half the period for these series because their two eclipses per cycle concentrate power at twice the frequency, whereas the model reads the full cycle from the bands in its image. Across the five pulsating classes, accuracy ranges from $0.969$ to $0.997$, while the two quasi-periodic classes are harder, at $0.811\pm0.003$ and $0.878\pm0.004$, because their cycle shapes vary from one cycle to the next.

We also examine how accuracy changes with the true period length (Table~\ref{tab:plen}). Accuracy reaches $0.996\pm0.001$ below $0.1$ day and remains above $0.93$ up to $3.2$ days. Above $3.2$ days, where recordings contain fewer than about eight cycles, it falls to $0.832\pm0.004$. The model nevertheless leads the periodogram in every period range, where the latter reaches between $0.432$ and $0.750$.

\begin{table}[!htbp]
\centering
\footnotesize
\setlength{\tabcolsep}{4pt}
\begin{tabular}{@{}lcccc@{}}
\toprule
& Seed 42 & Seed 0 & Seed 1 & Mean \\
\midrule
\multicolumn{5}{@{}l}{\emph{Synthetic test, $14{,}742$ series}} \\
Accuracy within $10\%$ & 0.942 & 0.943 & 0.941 & \textbf{0.942} \\
\quad at the real class mix & 0.864 & 0.867 & 0.868 & 0.867 \\
MAE in $\log_{10}P$ & 0.0169 & 0.0161 & 0.0174 & 0.0168 \\
\midrule
\multicolumn{5}{@{}l}{\emph{Real hold-out, $6{,}753$ recordings}} \\
Agreement within $10\%$ & 0.618 & 0.609 & 0.586 & 0.605 \\
\quad multiples accepted & 0.802 & 0.794 & 0.791 & 0.796 \\
\midrule
\multicolumn{5}{@{}l}{\emph{Real hold-out, $4{,}161$ folded by the reference}} \\
Fold win & 0.605 & 0.602 & 0.584 & \textbf{0.597} \\
On the reference harmonic & 0.732 & 0.727 & 0.704 & 0.721 \\
\quad tighter among these & 0.826 & 0.828 & 0.829 & 0.828 \\
\bottomrule
\end{tabular}
\caption{Per-seed values behind Table~1 of the main paper. The real class mix reweights the synthetic classes by their shares among the real recordings. Multiples accepted counts an estimate within $10\%$ of $k\Pref$ for $k\in\{\tfrac14,\tfrac13,\tfrac12,1,2,3,4\}$.}
\label{tab:perseed}
\end{table}

\section{Fold quality on real recordings}
\label{app:fold}

The network places the period on the correct multiple, but the second stage must refine it to produce a clean fold across the recording. On the $4{,}161$ recordings folded by the reference, the fold win rises from $0.187\pm0.004$ to $0.597\pm0.011$, while the share on the reference multiple changes only from $0.696\pm0.013$ to $0.721\pm0.012$. Most of the improvement therefore comes from greater precision rather than a change in the selected multiple (Table~\ref{tab:foldperiod}).

The gain is largest for recordings with many cycles, which require finer period estimates (Appendix~\ref{app:refine}). Below $0.1$ days, where a recording holds more than $270$ cycles, the fold win rises from $0.001\pm0.001$ to $0.501\pm0.014$, compared with $0.321\pm0.005$ to $0.671\pm0.003$ above $3.2$ days (Table~\ref{tab:foldperiod}). Across all $68{,}990$ recordings, agreement within $1\%$ of the reference rises from $0.264$ to $0.422$.

\begin{table}[!htbp]
\centering
\footnotesize
\setlength{\tabcolsep}{4pt}
\begin{tabular}{@{}lrcccc@{}}
\toprule
& & \multicolumn{2}{c}{On the reference multiple} & \multicolumn{2}{c}{Fold win} \\
\cmidrule(lr){3-4}\cmidrule(l){5-6}
$\Pref$ (d) & $n$ & Stage 1 & Stage 2 & Stage 1 & Stage 2 \\
\midrule
$<0.1$ & 324 & 0.774 & 0.782 & 0.001 & \textbf{0.501} \\
$0.1$--$0.32$ & 287 & 0.473 & 0.567 & 0.006 & \textbf{0.463} \\
$0.32$--$1$ & 595 & 0.564 & 0.614 & 0.030 & \textbf{0.495} \\
$1$--$3.2$ & 958 & 0.717 & 0.717 & 0.123 & \textbf{0.578} \\
$>3.2$ & 1{,}997 & 0.745 & 0.767 & 0.321 & \textbf{0.671} \\
\midrule
All & 4{,}161 & 0.696 & 0.721 & 0.187 & \textbf{0.597} \\
\bottomrule
\end{tabular}
\caption{Real hold-out recordings that the reference folds, by reference period, before (stage 1) and after (stage 2) the second stage. Mean of three seeds. The share on the reference multiple counts estimates within $10\%$ of $\Pref$, and the fold win follows Eq.~\eqref{eq:foldwin}.}
\label{tab:foldperiod}
\end{table}

We examine whether fold quality varies across classes and whether the main constraint is selecting the reference multiple or refining the period on that multiple. Among estimates on the reference multiple, the share that folds more tightly than the reference remains high across all classes, ranging from $0.691\pm0.001$ for pulsating type 2 to $0.855\pm0.004$ for detached eclipsing recordings, with $0.799\pm0.005$ and $0.848\pm0.001$ for the two quasi-periodic types (Table~\ref{tab:foldclass}). The fold win is highest for detached eclipsing recordings at $0.728\pm0.005$, while quasi-periodic type 2, the largest class with $2{,}228$ recordings, reaches $0.641\pm0.012$. Quasi-periodic type 1 reaches a fold win of $0.488\pm0.010$, largely because only $0.611\pm0.012$ of its estimates select the reference multiple, even though estimates that select that multiple fold more tightly than the reference in $0.799\pm0.005$ of cases. Its changing cycle shapes make the reference multiple less sharply defined, consistent with the fold statistic preferring twice the true period for $47.3\%$ of quasi-periodic synthetic series (Appendix~\ref{app:protocol}), while pulsating type 2 demands finer precision because its short periods produce many cycles per recording (Table~\ref{tab:foldperiod}).

\begin{table}[!htbp]
\centering
\footnotesize
\setlength{\tabcolsep}{4pt}
\begin{tabular}{@{}lrccc@{}}
\toprule
Class & $n$ & On harmonic & Tighter there & Fold win \\
\midrule
Pulsating, type 2 & 200 & 0.740 & 0.691 & 0.512 \\
Eclipsing, detached & 271 & 0.851 & 0.855 & 0.728 \\
Eclipsing, contact & 90 & 0.815 & 0.818 & 0.667 \\
Quasi-periodic, type 1 & 1{,}261 & 0.611 & 0.799 & 0.488 \\
Quasi-periodic, type 2 & 2{,}228 & 0.757 & 0.848 & 0.641 \\
Other six classes & 111 & 0.823 & 0.865 & 0.712 \\
\midrule
All & 4{,}161 & 0.721 & 0.828 & \textbf{0.597} \\
\bottomrule
\end{tabular}
\caption{Fold quality by catalogue class on the same recordings, mean of three seeds. The six smallest classes hold fewer than $30$ recordings each and are pooled.}
\label{tab:foldclass}
\end{table}

\section{Ablations}
\label{app:ablations}

We examine why fold win varies across the ablation arms. A fold win requires two things. The estimate must land on the reference multiple, and it must fold more tightly than the reference.

For arms with a distributional head, the share of estimates on the reference multiple that fold more tightly than the reference stays between $0.817$ and $0.843$. The share that lands on the reference multiple varies much more, from $0.647$ for periodogram tokens to $0.778$ for the density-only arm. The density-only arm leads on both measures, at $0.778$ and $0.843$, and achieves the highest fold win of $0.655\pm0.002$. Removing the auxiliary losses or the lag-based positional initialization keeps both factors within one point of the headline model, inside the seed spread of $\pm0.015$, so the result does not depend on either component.

The scalar head performs worse on both measures, at $0.576$ and $0.790$, giving a fold win of $0.455\pm0.005$. Since every arm uses the same second stage, the similar precision across distributional arms shows that their main difference is how reliably the input identifies the correct multiple. The scalar head cannot represent two candidate multiples at once, which reduces both its ability to select the reference multiple and its fold win.

\begin{table*}[!t]
\centering
\scriptsize\setlength{\tabcolsep}{3pt}

\adjustbox{max width=\linewidth}{\begin{tabular}{@{}lcccccccc@{}}
\toprule
Arm & $n$ & \multicolumn{2}{c}{Synthetic test} & \multicolumn{3}{c}{Hold-out fold quality} & \multicolumn{2}{c}{Real agreement} \\ \cmidrule(lr){3-4}\cmidrule(lr){5-7}\cmidrule(l){8-9} & & $w_{10}\uparrow$ & MAE$\downarrow$ & fold win$\uparrow$ & on harm.$\uparrow$ & win $|$ same harm.$\uparrow$ & hold-out $w_{10}$ & all $w_{10}$ \\
\midrule
\multicolumn{9}{@{}l}{\textit{Image channels}} \\
\quad Two-channel (main) & 3 & $0.942 \pm 0.001$ & $\mathbf{0.0168 }\pm\mathbf{ 0.0005}$ & $0.721 \pm 0.015$ & $0.597 \pm 0.011$ & $0.828 \pm 0.002$ & $0.605 \pm 0.014$ & $0.608 \pm 0.012$ \\
\quad Density only & 3 & $0.937 \pm 0.002$ & $0.0199 \pm 0.0007$ & $\mathbf{0.778 }\pm\mathbf{ 0.003}$ & $\mathbf{0.655 }\pm\mathbf{ 0.002}$ & $\mathbf{0.843 }\pm\mathbf{ 0.003}$ & $\mathbf{0.685 }\pm\mathbf{ 0.005}$ & $\mathbf{0.692 }\pm\mathbf{ 0.004}$ \\
\quad Wavelet only & 3 & $0.934 \pm 0.002$ & $0.0175 \pm 0.0004$ & $0.693 \pm 0.011$ & $0.566 \pm 0.013$ & $0.817 \pm 0.005$ & $0.570 \pm 0.010$ & $0.574 \pm 0.008$ \\
\midrule
\multicolumn{9}{@{}l}{\textit{Input representation (same backbone, head, loss, data)}} \\
\quad Periodogram tokens & 3 & $0.909 \pm 0.007$ & $0.0248 \pm 0.0005$ & $0.647 \pm 0.018$ & $0.538 \pm 0.016$ & $0.831 \pm 0.004$ & $0.501 \pm 0.022$ & $0.511 \pm 0.023$ \\
\quad Structure-function tokens & 3 & $0.918 \pm 0.003$ & $0.0262 \pm 0.0003$ & $0.747 \pm 0.011$ & $0.619 \pm 0.009$ & $0.828 \pm 0.002$ & $0.638 \pm 0.003$ & $0.642 \pm 0.004$ \\
\midrule
\multicolumn{9}{@{}l}{\textit{Training components}} \\
\quad No auxiliary losses & 3 & $0.939 \pm 0.000$ & $0.0179 \pm 0.0002$ & $0.731 \pm 0.007$ & $0.606 \pm 0.008$ & $0.829 \pm 0.004$ & $0.618 \pm 0.002$ & $0.618 \pm 0.003$ \\
\quad Scalar head (Huber) & 3 & $0.844 \pm 0.004$ & $0.0317 \pm 0.0005$ & $0.576 \pm 0.007$ & $0.455 \pm 0.005$ & $0.790 \pm 0.007$ & $0.389 \pm 0.007$ & $0.389 \pm 0.006$ \\
\quad Random positional init. & 3 & $\mathbf{0.942 }\pm\mathbf{ 0.000}$ & $0.0169 \pm 0.0004$ & $0.728 \pm 0.005$ & $0.603 \pm 0.004$ & $0.829 \pm 0.001$ & $0.617 \pm 0.006$ & $0.618 \pm 0.004$ \\
\bottomrule
\end{tabular}}
\caption{Ablations. Each row changes one part of the two-channel model, and data, split and recipe are otherwise identical. Mean $\pm$ s.d.\ over three seeds. Fold win is on the 4{,}161 hold-out recordings the reference period folds, after the same refinement. The fold win is the share on the reference harmonic (on harm.) times the share of those that fold tighter (win $|$ same harm.). Best per column in bold.}
\label{tab:abl}
\end{table*}

The density-only arm gains most on pulsating type 2, where agreement rises from $0.657\pm0.006$ for the two-channel model to $0.803\pm0.003$. It also improves on quasi-periodic type 1, from $0.478\pm0.011$ to $0.576\pm0.004$, and quasi-periodic type 2, from $0.654\pm0.017$ to $0.737\pm0.005$. On contact eclipsing recordings, the two models are comparable, at $0.937$ and $0.936$.

Detached eclipsing recordings show the opposite pattern. The wavelet-only arm reaches $0.787\pm0.001$, compared with $0.779\pm0.005$ for the two-channel model and $0.744\pm0.005$ for the density-only arm. With the same backbone, head and training, structure-function tokens reach $0.776\pm0.007$ on pulsating type 2, close to the density-only arm, whereas periodogram tokens reach $0.379\pm0.014$.

These results show that the channels are complementary. Density contributes more on pulsating and quasi-periodic recordings, while wavelet power contributes more on detached eclipsing recordings. The gap between lag-based inputs and periodogram tokens also shows that pulsating type 2 benefits from comparing values across lags rather than using the spectrum alone. On synthetic data the wavelet channel also removes large errors, since the two-channel model has the lowest error of all arms, an MAE of $0.0168\pm0.0005$ in $\log_{10}P$ against $0.0199\pm0.0007$ for the density-only arm, and avoiding such errors matters in the first stage because the second stage refines within the multiple it receives (Appendix~\ref{app:fold}).

\begin{table}[!htbp]
\centering
\footnotesize
\setlength{\tabcolsep}{2.5pt}
\begin{tabular}{@{}lccccc@{}}
\toprule
& Puls. & Ecl. & Ecl. & Quasi- & Quasi- \\
Arm & type 2 & det. & cont. & per. 1 & per. 2 \\
\midrule
Two channels (headline) & 0.657 & 0.779 & 0.937 & 0.478 & 0.654 \\
Density only & \textbf{0.803} & 0.744 & 0.936 & \textbf{0.576} & \textbf{0.737} \\
Wavelet only & 0.677 & \textbf{0.787} & 0.931 & 0.446 & 0.605 \\
Periodogram tokens & 0.379 & 0.738 & 0.835 & 0.371 & 0.585 \\
Structure-function tokens & 0.776 & 0.735 & 0.888 & 0.508 & 0.690 \\
No auxiliary losses & 0.660 & 0.776 & \textbf{0.942} & 0.485 & 0.668 \\
Scalar head (Huber) & 0.419 & 0.533 & 0.905 & 0.288 & 0.413 \\
Random positional init. & 0.692 & 0.779 & 0.935 & 0.491 & 0.661 \\
\bottomrule
\end{tabular}
\caption{Real agreement within $10\%$ of the reference on all $68{,}990$ recordings, by catalogue class, mean of three seeds. Classes as in Table~\ref{tab:foldclass}.}
\label{tab:ablclass}
\end{table}

\section{Published learned estimators}
\label{app:learned}

We retrain three published period estimators with different input representations and architectures \citep{blancato2022,claytor2022,schochet2026,kamai2025lightpred} to compare their designs under the same task and data as the dm-dt model. We retain their published architectures and losses, train from scratch on the same $120{,}240$ synthetic training series, and select configurations on the validation split using each method's published criterion. Each method is evaluated on the same $14{,}742$ synthetic test series and real recordings as the dm-dt model, including fold win after the same second stage, using one seed.

All three designs require regular sampling, so we bin each series onto a uniform 10-minute grid with $3{,}888$ bins over the $27$-day recording. This resolves periods down to $20$ minutes ($0.0139$ days), below every synthetic period and all but $0.02\%$ of real reference periods. We make only the further changes required by the task. We rescale the target to the logarithm of the period over the dm-dt output range, since the published target ranges of $1$ to $30$ or $0$ to $70$ days do not cover $0.007$ to $27$ days, drop the third design's smoothing step because it removes periods shorter than a day, and crop the first design's input to $3{,}882$ bins to satisfy its size checks. These choices allow us to compare the published designs on the same task rather than on the data for which they were originally developed.

\begin{table}[!htbp]
\centering
\footnotesize
\setlength{\tabcolsep}{2.5pt}
\begin{tabular}{@{}lcccccc@{}}
\toprule
& \multicolumn{2}{c}{Synthetic} & Real & \multicolumn{3}{c}{Hold-out, $4{,}161$ folded} \\
\cmidrule(lr){2-3}\cmidrule(lr){4-4}\cmidrule(l){5-7}
Model & w10 & MAE & agr. & On harm. & Tighter & Fold win \\
\midrule
Blancato et al. & 0.213 & 0.1111 & 0.215 & 0.427 & 0.806 & 0.344 \\
Claytor/Schochet & 0.733 & 0.0544 & 0.381 & 0.601 & 0.798 & 0.479 \\
LightPred & 0.885 & 0.0296 & 0.520 & 0.688 & 0.794 & 0.546 \\
\midrule
dm-dt (headline) & \textbf{0.942} & \textbf{0.0168} & \textbf{0.605} & \textbf{0.721} & \textbf{0.828} & \textbf{0.597} \\
\bottomrule
\end{tabular}
\caption{Published learned estimators against the headline model. Synthetic accuracy within $10\%$ and MAE in $\log_{10}P$ on the $14{,}742$ test series, real agreement within $10\%$ on the $6{,}753$ hold-out recordings, and the two factors of the fold win after the same second stage. Published models use one seed and dm-dt is the mean of three.}
\label{tab:learnedres}
\end{table}

On real recordings, the published designs achieve similar fold precision once they select the reference multiple (Table~\ref{tab:learnedres}). The share of estimates that fold more tightly than the reference is $0.806$, $0.798$ and $0.794$ for the binned-series, periodogram-image and autocorrelation networks, respectively, against $0.828$ for the dm-dt model. Their main difference is how often they select the reference multiple, with shares of $0.427$, $0.601$ and $0.688$, against $0.721$ for the dm-dt model. The resulting fold wins follow the same ordering, at $0.344$, $0.479$ and $0.546$, against $0.597$.

On synthetic series, the autocorrelation network is the strongest published design, reaching $0.885$ accuracy within $10\%$ and an MAE of $0.0296$, compared with $0.942$ and $0.0168$ for the dm-dt model. It comes close on short-period pulsating types (Table~\ref{tab:learnedclass}), but has lower accuracy on detached eclipsing series and both quasi-periodic types. The periodogram-image network also falls behind on detached eclipsing series, reaching $0.534$, while the binned-series network reaches only $0.015$ to $0.031$ on pulsating types 3 to 5, whose periods are shorter than a day.

These results point to multiple selection as the main difference between the designs, rather than the precision of estimates once they select the reference multiple. Selection is particularly difficult for detached eclipsing and quasi-periodic series, where two dips per cycle or changing cycle shapes make different period multiples difficult to distinguish. The dm-dt image retains comparisons across lags at every period multiple, allowing the network to use this structure when selecting the period.

\begin{table}[!htbp]
\centering
\footnotesize
\setlength{\tabcolsep}{3pt}
\begin{tabular}{@{}lcccc@{}}
\toprule
Class & Blancato & Claytor & LightPred & dm-dt \\
\midrule
Pulsating, type 1 & 0.568 & 0.802 & 0.901 & \textbf{0.969} \\
Pulsating, type 2 & 0.152 & 0.864 & 0.977 & \textbf{0.997} \\
Pulsating, type 3 & 0.015 & 0.704 & 0.985 & \textbf{0.986} \\
Pulsating, type 4 & 0.031 & 0.911 & 0.992 & \textbf{0.994} \\
Pulsating, type 5 & 0.022 & 0.906 & 0.983 & \textbf{0.996} \\
Eclipsing, detached & 0.310 & 0.534 & 0.722 & \textbf{0.877} \\
Eclipsing, semi-detached & 0.272 & 0.730 & 0.895 & \textbf{0.973} \\
Eclipsing, contact & 0.251 & 0.636 & \textbf{0.976} & 0.945 \\
Quasi-periodic, type 1 & 0.211 & 0.615 & 0.705 & \textbf{0.811} \\
Quasi-periodic, type 2 & 0.298 & 0.648 & 0.724 & \textbf{0.878} \\
\bottomrule
\end{tabular}
\caption{Synthetic test accuracy within $10\%$ by class. Classes as in Table~\ref{tab:perclass}.}
\label{tab:learnedclass}
\end{table}

\section{Controls}
\label{app:controls}

We test whether the model estimates periods from recurrence or relies on shortcuts based on class membership or value statistics (Table~\ref{tab:controls}). Shuffling the values across their original sampling times preserves the sampling pattern and value distribution but destroys their temporal order. Accuracy then falls from $0.945$ to $0.038$ on synthetic series, and real agreement falls from $0.729$ to $0.037$.

A class-based predictor performs poorly as well. Predicting the median period of the true class reaches only $0.201$ on synthetic series and $0.096$ on the real hold-out, compared with $0.942$ and $0.605$ for the model. Using the predicted class gives $0.201$ and $0.117$. The model also reaches $0.833$ accuracy on $2{,}983$ test series whose periods are drawn independently of class, including $0.798$ on the $62\%$ whose periods lie outside their class's training range, where the class median recovers none. Even when the class head predicts the wrong class, the period remains within $10\%$ for $0.746$ of synthetic series and $0.506$ of real recordings.

Together, these controls show that period estimation depends on temporal order rather than class membership or the distribution of values alone.

\begin{table}[!htbp]
\centering
\footnotesize
\setlength{\tabcolsep}{4pt}
\begin{tabular}{@{}lcc@{}}
\toprule
& Synthetic & Real \\
\midrule
\multicolumn{3}{@{}l}{\emph{Time order}} \\
Values in time order & 0.945 & 0.729 \\
Values shuffled over the same times & 0.038 & 0.037 \\
\midrule
\multicolumn{3}{@{}l}{\emph{Class prior}} \\
Model & \textbf{0.942} & \textbf{0.605} \\
Median period of the true class & 0.201 & 0.096 \\
Median period of the predicted class & 0.201 & 0.117 \\
\midrule
\multicolumn{3}{@{}l}{\emph{Class-blind periods, $2{,}983$ series}} \\
Model, all & \textbf{0.833} & -- \\
\quad inside the class training range ($38\%$) & 0.890 & -- \\
\quad outside it ($62\%$) & 0.798 & -- \\
Median period of the true class, all & 0.025 & -- \\
\quad outside the class training range & 0.000 & -- \\
\midrule
\multicolumn{3}{@{}l}{\emph{Wrong class}} \\
Class head correct (share) & 0.914 & 0.500 \\
Period, class correct & 0.961 & 0.712 \\
Period, class wrong & 0.746 & 0.506 \\
\bottomrule
\end{tabular}
\caption{Controls. Values are accuracy within $10\%$ of the true period on synthetic series and agreement within $10\%$ of the reference on real recordings, except the share of correct class predictions. Time order uses seed 42 on up to $100$ series per class ($1{,}000$ synthetic, $590$ real). The predicted class comes from seed 42. Other rows are means of three seeds. Real rows use the hold-out, except wrong class, which uses all recordings of the ten training classes.}
\label{tab:controls}
\end{table}

We next examine whether these controls hold across all classes (Table~\ref{tab:controlsclass}). With values in their original time order, accuracy ranges from $0.76$ to $1.00$ across the ten classes. Shuffling reduces it to between $0.00$ and $0.10$ in every class, showing that none retains its accuracy without temporal order.

When periods are drawn independently of class, the five pulsating types reach between $0.812$ and $0.975$, while the two quasi-periodic types reach $0.842$ and $0.870$. The three eclipsing types reach $0.735$, $0.756$ and $0.519$, with contact eclipsing lowest. Every class remains well above the class-based prediction, which recovers none of the series whose periods lie outside its training range. Contact eclipsing is the exception because its two similar dips per cycle make half the period a close alternative, and the network has no training examples at unfamiliar periods to distinguish them. The remaining classes retain most of their accuracy at unfamiliar periods, confirming that the model reads period from temporal recurrence rather than class membership.

\begin{table}[!htbp]
\centering
\footnotesize
\setlength{\tabcolsep}{3pt}
\begin{tabular}{@{}lccc@{}}
\toprule
& \multicolumn{2}{c}{Time order} & Class-blind \\
\cmidrule(lr){2-3}\cmidrule(l){4-4}
Class & Ordered & Shuffled & periods \\
\midrule
Pulsating, type 1 & 0.98 & 0.04 & 0.951 \\
Pulsating, type 2 & 0.99 & 0.00 & 0.812 \\
Pulsating, type 3 & 0.97 & 0.02 & 0.949 \\
Pulsating, type 4 & 1.00 & 0.00 & 0.975 \\
Pulsating, type 5 & 1.00 & 0.05 & 0.921 \\
Eclipsing, detached & 0.87 & 0.10 & 0.735 \\
Eclipsing, semi-detached & 1.00 & 0.02 & 0.756 \\
Eclipsing, contact & 0.96 & 0.04 & 0.519 \\
Quasi-periodic, type 1 & 0.76 & 0.05 & 0.842 \\
Quasi-periodic, type 2 & 0.92 & 0.06 & 0.870 \\
\bottomrule
\end{tabular}
\caption{Controls by class on synthetic series, accuracy within $10\%$. Time order uses seed 42 on $100$ series per class. Class-blind periods are the mean of three seeds on about $300$ series per class.}
\label{tab:controlsclass}
\end{table}

\section{The class head}
\label{app:classhead}

During training, the class token carries a label-smoothed classification loss and a supervised contrastive loss \citep{khosla2020} that pulls series of the same class together in a $64$-dimensional projection (Table~\ref{tab:network}), and both are discarded before inference, so the period head never receives the class. The class head therefore measures how well the shared representation separates the ten classes. It reaches $0.914\pm0.002$ accuracy and $0.915\pm0.002$ balanced accuracy on synthetic series, with most errors occurring between the two quasi-periodic types. On real recordings, balanced accuracy is $0.742\pm0.008$, compared with a chance level of $0.100$, and $0.740\pm0.019$ on the hold-out. Recall is at least $0.641$ for eight classes, reaching $0.927$ for detached eclipsing and $0.960$ for pulsating type 4, but falls to $0.249$ for quasi-periodic type 1.

The shared representation therefore separates most classes on real recordings as well as synthetic series. The two quasi-periodic types remain hardest to distinguish, consistent with their shared irregular cycle shapes and lower period accuracy (Appendix~\ref{app:results}, Figures~\ref{fig:gal_confusion} and~\ref{fig:gal_embed}).

\begin{table}[!htbp]
\centering
\footnotesize
\setlength{\tabcolsep}{3pt}
\begin{tabular}{@{}lcccr@{}}
\toprule
& \multicolumn{2}{c}{Synthetic} & \multicolumn{2}{c}{Real} \\
\cmidrule(lr){2-3}\cmidrule(l){4-5}
Class & Recall & F1 & Recall & $n$ \\
\midrule
Pulsating, type 1 & 0.974 & 0.975 & 0.891 & 165 \\
Pulsating, type 2 & 0.996 & 0.993 & 0.712 & 4{,}845 \\
Pulsating, type 3 & 0.986 & 0.969 & 0.842 & 158 \\
Pulsating, type 4 & 0.991 & 0.994 & 0.960 & 276 \\
Pulsating, type 5 & 0.996 & 0.992 & 0.790 & 111 \\
Eclipsing, detached & 0.965 & 0.965 & 0.927 & 3{,}501 \\
Eclipsing, semi-detached & 0.881 & 0.903 & 0.641 & 264 \\
Eclipsing, contact & 0.909 & 0.912 & 0.834 & 932 \\
Quasi-periodic, type 1 & 0.733 & 0.725 & 0.249 & 22{,}876 \\
Quasi-periodic, type 2 & 0.714 & 0.719 & 0.574 & 35{,}115 \\
\midrule
Accuracy & 0.914 & & 0.500 & \\
Balanced accuracy & 0.915 & & \textbf{0.742} & 68{,}243 \\
\bottomrule
\end{tabular}
\caption{Class head of the headline model, mean of three seeds. Real labels come from a published catalogue classifier \citep{gao2025} and are not ground truth. Balanced accuracy is the mean recall over the ten classes, with chance at $0.100$. On synthetic series $25\%$ of quasi-periodic type 1 is assigned to type 2 and $27\%$ of type 2 to type 1, and no other pair exceeds $7\%$.}
\label{tab:classheadclass}
\end{table}

We examine whether class information depends on the input representation and whether period accuracy requires correct class predictions. On synthetic series, class accuracy remains high across all arms, ranging from $0.878$ for periodogram tokens to $0.914$ for the headline model. On real recordings, lag-based inputs reach balanced accuracies between $0.733$ and $0.765$, with $0.742\pm0.008$ for the headline model and $0.765\pm0.001$ for structure-function tokens, while periodogram tokens reach $0.570\pm0.002$. The hold-out results follow the same ordering.

The headline model estimates the period within $10\%$ of the reference for $0.712\pm0.001$ of recordings classified correctly and $0.506\pm0.018$ of those classified incorrectly, both well above the $0.096$ achieved by predicting the median period of the true class. Removing both class losses changes every period score by less than two points (Appendix~\ref{app:ablations}). Thus, lag-based inputs preserve cycle shape across synthetic and real recordings, while a spectrum retains frequency power but loses how values relate across lags. The class head therefore diagnoses the information in the shared representation rather than determining the period estimate.

\begin{table}[!htbp]
\centering
\footnotesize
\setlength{\tabcolsep}{3pt}
\begin{tabular}{@{}lcccc@{}}
\toprule
& \multicolumn{2}{c}{Synthetic} & \multicolumn{2}{c}{Real, balanced acc.} \\
\cmidrule(lr){2-3}\cmidrule(l){4-5}
Arm & Acc. & Bal. acc. & All & Hold-out \\
\midrule
Two channels (headline) & \textbf{0.914} & \textbf{0.915} & 0.742 & 0.740 \\
Density only & 0.900 & 0.902 & 0.736 & 0.727 \\
Wavelet only & 0.907 & 0.908 & 0.733 & 0.726 \\
Periodogram tokens & 0.878 & 0.879 & 0.570 & 0.563 \\
Structure-function tokens & 0.890 & 0.891 & \textbf{0.765} & \textbf{0.752} \\
Random positional init. & 0.911 & 0.912 & 0.746 & 0.743 \\
\bottomrule
\end{tabular}
\caption{Class head across the ablation arms that train it, mean of three seeds. Arms without the class loss have no trained head.}
\label{tab:classheadarms}
\end{table}

\section{Decoding and uncertainty}
\label{app:decoding}

The network predicts a distribution over $224$ bins of log period. We convert it to a single estimate using the expectation, chosen before evaluating real recordings. However, when the distribution has peaks at different period multiples, the expectation can lie between them.

We compare this with arg-max and local-mode decoding, which select the dominant peak (Table~\ref{tab:decoders}). On real recordings, both improve agreement from $0.608$ to $0.629$ for the headline model on all recordings and from $0.605$ to $0.627$ on the hold-out. The density-only arm also improves from $0.692$ to $0.710$. On synthetic series, accuracy changes only from $0.942$ to $0.946$.

Arg-max increases the synthetic MAE from $0.0168$ to $0.0195$, since it returns a bin centre. Averaging the $17$ bins around the peak in the local mode reduces it to $0.0171$. The larger gains on real recordings reflect their more frequent multiple ambiguities. We retain expectation decoding in all paper results, making the reported real agreement conservative.

With bin centres $c_k$ and predicted probabilities $p_k$, the local mode around the arg-max bin $k^\star$ and the width of the distribution are
\begin{equation}
\begin{aligned}
\hat\ell_{\mathrm{loc}}&=\frac{\sum_{\lvert k-k^\star\rvert\le8}p_kc_k}{\sum_{\lvert k-k^\star\rvert\le8}p_k},\\
\sigma&=\Big(\textstyle\sum_kp_kc_k^2-\big(\sum_kp_kc_k\big)^2\Big)^{1/2}.
\end{aligned}
\label{eq:locwidth}
\end{equation}

\begin{table}[!htbp]
\centering
\footnotesize
\setlength{\tabcolsep}{3pt}
\begin{tabular}{@{}lcccc@{}}
\toprule
& \multicolumn{2}{c}{Synthetic} & \multicolumn{2}{c}{Real agreement} \\
\cmidrule(lr){2-3}\cmidrule(l){4-5}
Decoder & w10 & MAE & All & Hold-out \\
\midrule
\multicolumn{5}{@{}l}{\emph{Two channels (headline)}} \\
Expectation & 0.942 & \textbf{0.0168} & 0.608 & 0.605 \\
Arg-max & \textbf{0.946} & 0.0195 & \textbf{0.629} & \textbf{0.627} \\
Local mode & \textbf{0.946} & 0.0171 & \textbf{0.629} & \textbf{0.627} \\
\midrule
\multicolumn{5}{@{}l}{\emph{Density only}} \\
Expectation & 0.937 & 0.0199 & 0.692 & 0.685 \\
Arg-max & 0.943 & -- & 0.710 & -- \\
\bottomrule
\end{tabular}
\caption{The same predicted distribution decoded three ways, mean of three seeds. MAE is in $\log_{10}P$. All tables in the paper use expectation decoding.}
\label{tab:decoders}
\end{table}

The width of the predicted distribution measures uncertainty through the standard deviation of log period. It ranks incorrect predictions with an AUROC of $0.912$ on synthetic series and $0.722$ on the real hold-out.

Keeping only the $90\%$ most confident synthetic predictions raises accuracy within $10\%$ from $0.942$ to $0.986$, reaching $0.991$ at $70\%$. On real recordings, agreement rises from $0.605$ to $0.659$, $0.697$, $0.727$ and $0.764$ as the retained share decreases from $100\%$ to $50\%$.

Wide distributions often reflect uncertainty between period multiples. The weaker ranking on real recordings partly reflects reference errors, since some apparent misses select a different multiple rather than an incorrect period (Appendix~\ref{app:protocol}). Available from the same forward pass at no extra cost, the width provides a way to reject uncertain predictions.

\begin{table}[!htbp]
\centering
\footnotesize
\setlength{\tabcolsep}{4pt}
\begin{tabular}{@{}lccccc@{}}
\toprule
Kept (narrowest) & 100\% & 90\% & 80\% & 70\% & 50\% \\
\midrule
Synthetic & 0.942 & 0.986 & 0.990 & 0.991 & 0.993 \\
Real hold-out & 0.605 & 0.659 & 0.697 & \textbf{0.727} & 0.764 \\
\bottomrule
\end{tabular}
\caption{Accuracy within $10\%$ on synthetic series and agreement within $10\%$ on the real hold-out when only the predictions with the narrowest distributions are kept, mean of three seeds. The width ranks misses with an AUROC of $0.912$ on synthetic series and $0.722$ on the hold-out.}
\label{tab:selective}
\end{table}

\section{Other domains}
\label{app:other}

We apply the same image and network, without domain-specific architectural changes, to video, tide gauges, gene expression and a second stellar survey. Per-seed results are in Table~\ref{tab:otherseeds}.

\begin{table}[!htbp]
\centering
\footnotesize
\setlength{\tabcolsep}{2pt}
\begin{tabular}{@{}lccccc@{}}
\toprule
& Seed 1 & Seed 2 & Seed 3 & Mean & Other \\
\midrule
\multicolumn{6}{@{}l}{\emph{Video, trained on RepCount only (MAE$\downarrow$ / OBO$\uparrow$)}} \\
QUVA MAE & 0.312 & 0.298 & 0.324 & \textbf{0.311} & 0.495 \\
QUVA OBO & 0.550 & 0.570 & 0.570 & \textbf{0.563} & 0.250 \\
UCFRep MAE & 0.585 & 0.525 & 0.713 & 0.608 & \textbf{0.461} \\
UCFRep OBO & 0.467 & 0.495 & 0.410 & \textbf{0.457} & 0.333 \\
\midrule
\multicolumn{6}{@{}l}{\emph{Tides, $2{,}023$ windows (tighter / looser)}} \\
vs Pgram & 976/774 & 1{,}055/773 & 1{,}021/710 & \textbf{1{,}017/752} & -- \\
vs harm.\ Pgram & 850/817 & 649/616 & 810/759 & \textbf{770/731} & -- \\
\midrule
\multicolumn{6}{@{}l}{\emph{Circadian, 2 h sampling over 48 h, noise 0.3 (ROC-AUC)}} \\
Cycling detection & 0.968 & 0.966 & 0.965 & \textbf{0.966} & 0.931 \\
\midrule
\multicolumn{6}{@{}l}{\emph{Second stellar survey, $2{,}204$ stars (fold win)}} \\
Full 90 d & 0.849 & 0.875 & 0.830 & \textbf{0.852} & 0.688 \\
\quad on catalogue harm.\ & 0.929 & 0.946 & 0.927 & \textbf{0.934} & 0.717 \\
Random 25\% & 0.746 & 0.789 & 0.723 & \textbf{0.753} & 0.652 \\
First 27 d & 0.191 & 0.179 & 0.184 & \textbf{0.184} & 0.172 \\
\bottomrule
\end{tabular}
\caption{Per-seed values behind Table~3 of the main paper. Other is FRRC \citep{li2023frrc} for video, the best of four published detectors (ARSER) for circadian data, and a periodogram with the same second stage for the stellar survey. Tide counts are windows whose dense record the dm-dt period folds tighter or looser than the period of a periodogram (Pgram) or of a periodogram with harmonic terms (harm.\ Pgram).}
\label{tab:otherseeds}
\end{table}

\subsection{Repetition counting in video}
\label{app:video}
Each video is represented by the first principal component of per-frame features from a frozen DINOv3 encoder \citep{simeoni2025dinov3}. We train only the network, initialise it from a period model trained on wrist pulse recordings \citep{reiss2019dalia}, and train on RepCount \citep{hu2022transrac}, selecting all settings on its validation set. Without fine-tuning, QUVA \citep{runia2018quva} reaches an MAE of $0.311\pm0.011$ and off-by-one accuracy of $0.563\pm0.009$, against $0.495$ and $0.250$ for FRRC \citep{li2023frrc}. On UCFRep \citep{zhang2020ucfrep}, off-by-one accuracy is $0.457\pm0.036$ against $0.333$, while MAE is $0.608\pm0.078$, above FRRC's $0.461$. Periodogram and FFT baselines on the same series give QUVA MAEs of $0.579$ and $0.560$, showing that the gain comes from the image and network.

\subsection{Tide gauges}
\label{app:tides}
We cut hourly sea-level records \citep{caldwell2015} into 60-day windows and thin them to 60 to 120 irregular samples. We train on $92{,}896$ windows and test on $2{,}023$ windows from $56$ stations. Each method uses the same second stage, and we evaluate its period by folding the dense hourly record withheld from the method. The dm-dt period folds tighter than the periodogram on $1{,}017$ windows and looser on $752$, leading in every seed. Against a periodogram with harmonic terms, the split is $770$ to $731$. Since tides combine several components with close periods, the withheld record provides a fairer test than agreement with a single reference period.

\subsection{Circadian gene expression}
\label{app:circadian}
TimeTrial \citep{nesscohn2020} provides synthetic gene-expression series with known cycling labels. We train the network to distinguish cycling from non-cycling series and use its predicted cycling probability as the score. At $2$-hour sampling over $48$ hours, ROC-AUC is $0.996$, $0.966$ and $0.920$ at noise levels $0.2$, $0.3$ and $0.4$, against $0.955$, $0.931$ and $0.898$ for the best of JTK\_CYCLE \citep{hughes2010}, RAIN \citep{thaben2014}, ARSER \citep{yang2010arser} and BooteJTK \citep{hutchison2018}. The network leads in $28$ of the $30$ sampling and noise settings.

\subsection{A second stellar survey}
\label{app:kepler}
Kepler recordings span about $90$ days, with a median of $4{,}358$ points. Reference periods come from published rotation and eclipsing catalogues \citep{borucki2010,mcquillan2014,kirk2016}. We split $28{,}118$ stars for training, $3{,}459$ for validation and $3{,}527$ for testing, and fine-tune the synthetic-trained network on the catalogue periods. Both the network's estimates and the periodogram use the same second stage. On the $2{,}204$ test stars whose catalogue periods produce sufficiently tight folds, the network's fold win is $0.852$ against $0.688$, and $0.934$ of its estimates lie on a catalogue harmonic against $0.717$. Without retraining, the model leads on a random quarter of each recording, $0.753$ against $0.652$, and matches the periodogram on the first $27$ days, $0.184$ against $0.172$. A model trained from scratch on the same labels reaches $0.071$ on the first $27$ days. Starting from the synthetic network therefore improves transfer to shorter and sparser recordings.

\clearpage
\onecolumn
\section{Visual examples}
\label{app:gallery}

\begin{figure}[!h]
\centering
\includegraphics[width=0.92\textwidth]{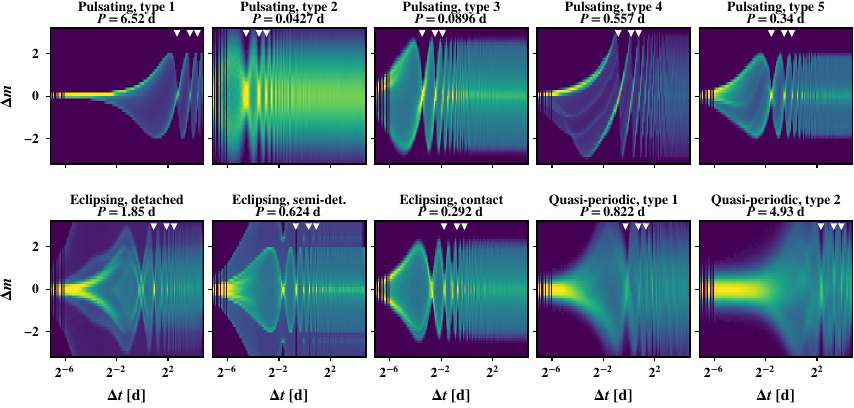}
\caption{Density channel $H^0$ of one real hold-out recording per class, shown as $\sqrt{p(\Delta m\mid\Delta t)}$ as in the main paper. Triangles mark $P^*$, $2P^*$ and $3P^*$ of the reference period. Every class places its bands at the triangles, from smooth pulsations to eclipses and quasi-periodic signals.}
\label{fig:gal_dmdt}
\vspace{0.5em}
\includegraphics[width=0.95\textwidth]{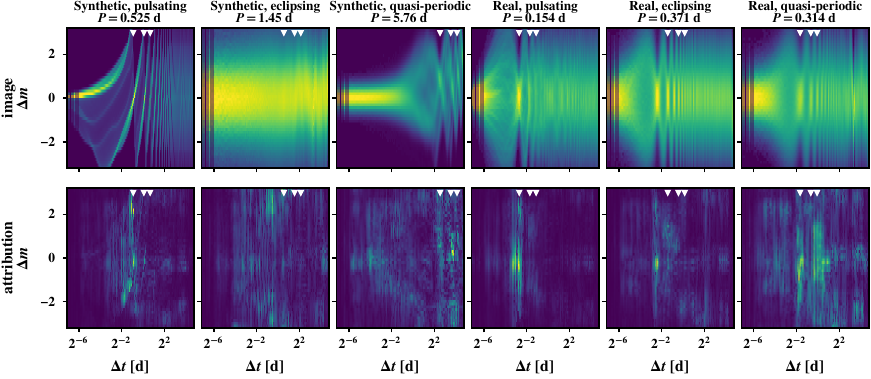}
\caption{Input image (top) and integrated-gradient attribution $\lvert A\rvert$ (bottom, Eq.~\eqref{eq:ig}) for three synthetic and three real series predicted correctly. Attribution concentrates on the band columns at $kP$ (triangles), as quantified in Table~\ref{tab:reads}.}
\label{fig:gal_attr}
\end{figure}

\begin{figure}[!t]
\centering
\includegraphics[width=0.7\textwidth]{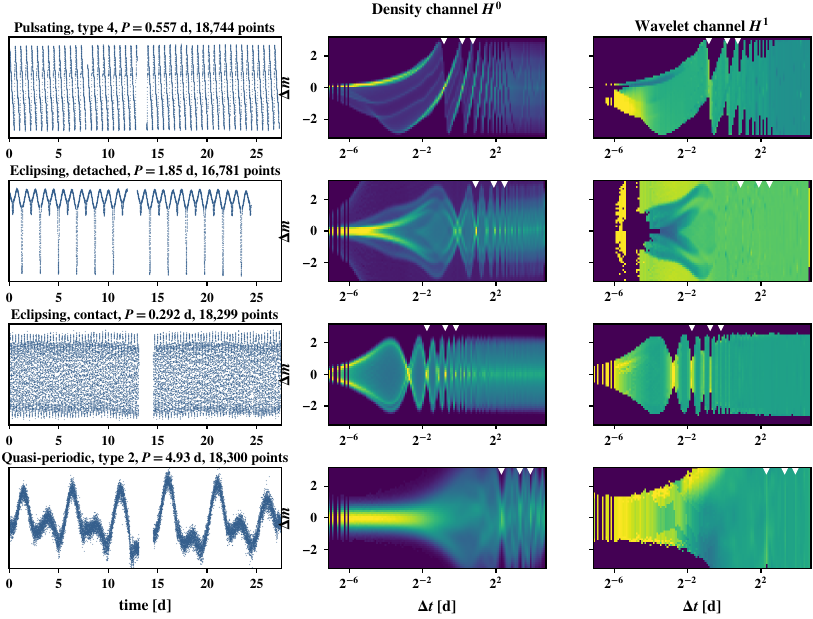}
\caption{Recording (left), density channel $H^0$ (middle) and wavelet channel $H^1$ (right) for four real recordings. $H^1$ is shown per column on the cells that hold pairs. Triangles mark multiples of the reference period.}
\label{fig:gal_channels}
\vspace{0.5em}
\includegraphics[width=0.58\textwidth]{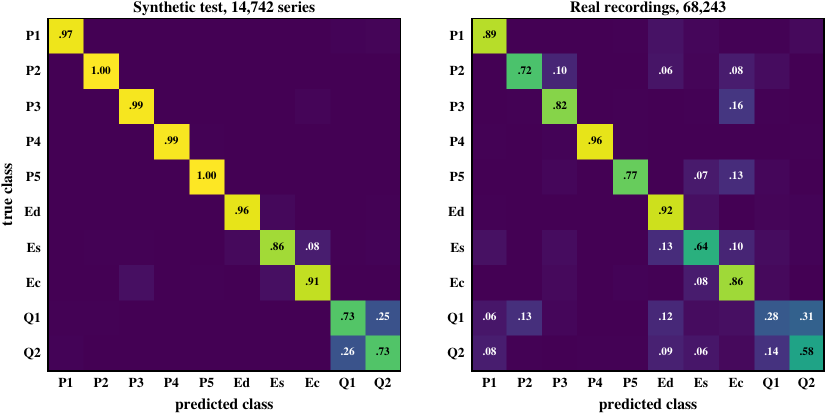}
\caption{Row-normalised confusion of the class head on synthetic test series and on real recordings of the ten training classes. P1 to P5 are the pulsating types, Ed, Es and Ec the detached, semi-detached and contact eclipsing types, and Q1 and Q2 the quasi-periodic types (Table~\ref{tab:classheadclass}). Errors concentrate between the two quasi-periodic types.}
\label{fig:gal_confusion}
\vspace{0.5em}
\includegraphics[width=0.92\textwidth]{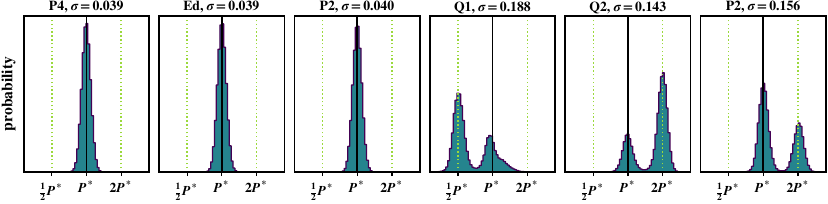}
\caption{Predicted distribution over the period for six real recordings, with $\tfrac12P^*$, $P^*$ and $2P^*$ marked. The first three are narrow on the reference period. The last three split their mass between multiples, which the width $\sigma$ (Eq.~\eqref{eq:locwidth}) flags for rejection (Appendix~\ref{app:decoding}).}
\label{fig:gal_posterior}
\end{figure}

\begin{figure}[!t]
\centering
\includegraphics[width=0.95\textwidth]{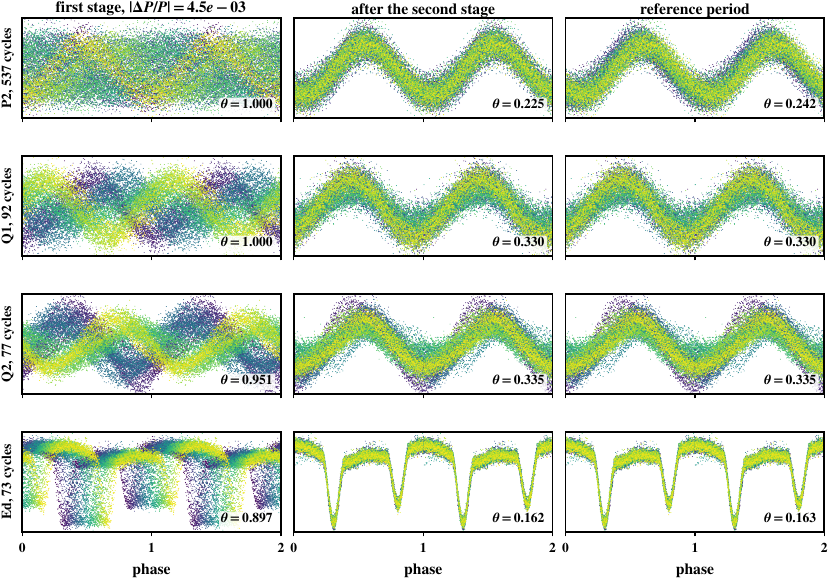}
\caption{Real recordings with many cycles folded at the first-stage period (left), after the second stage (middle) and at the reference period (right), with $\theta$ in each panel. Colour gives observation time, so a drifting fold appears as a colour gradient across phase. In these examples the second stage removes the drift and folds at least as tightly as the reference.}
\label{fig:gal_refine}
\vspace{0.5em}
\includegraphics[width=0.95\textwidth]{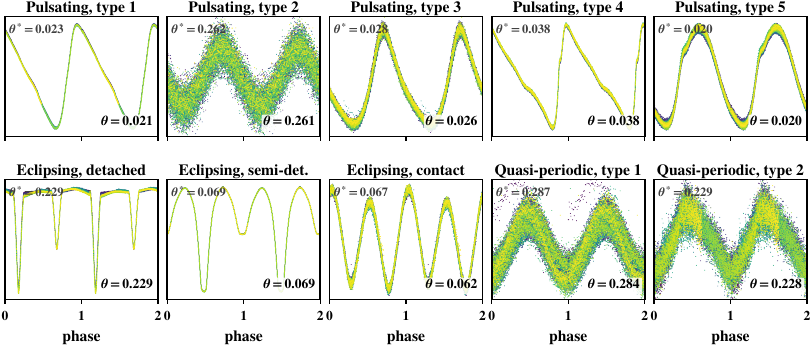}
\caption{One real hold-out recording per class folded at the final period, with its $\theta$ (bottom right) and the reference $\theta^*$ (top left). Colour gives observation time.}
\label{fig:gal_folds}
\end{figure}

\begin{figure}[!t]
\centering
\includegraphics[width=0.82\textwidth]{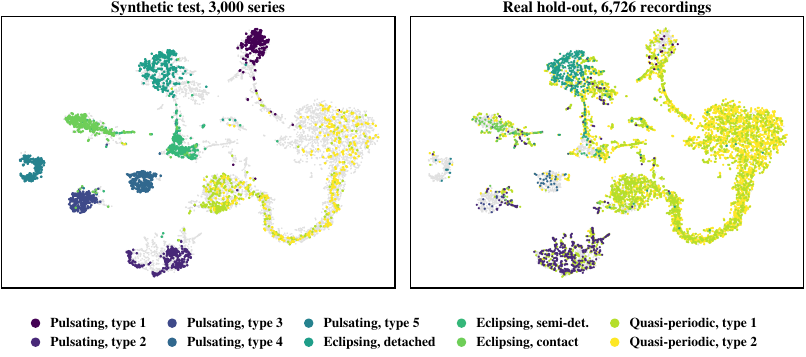}
\caption{Joint t-SNE of the supervised contrastive embedding of the class token for synthetic test series (left) and real hold-out recordings (right), with the other set in grey. Real recordings fall in the regions of their synthetic classes.}
\label{fig:gal_embed}
\vspace{0.5em}
\includegraphics[width=0.92\textwidth]{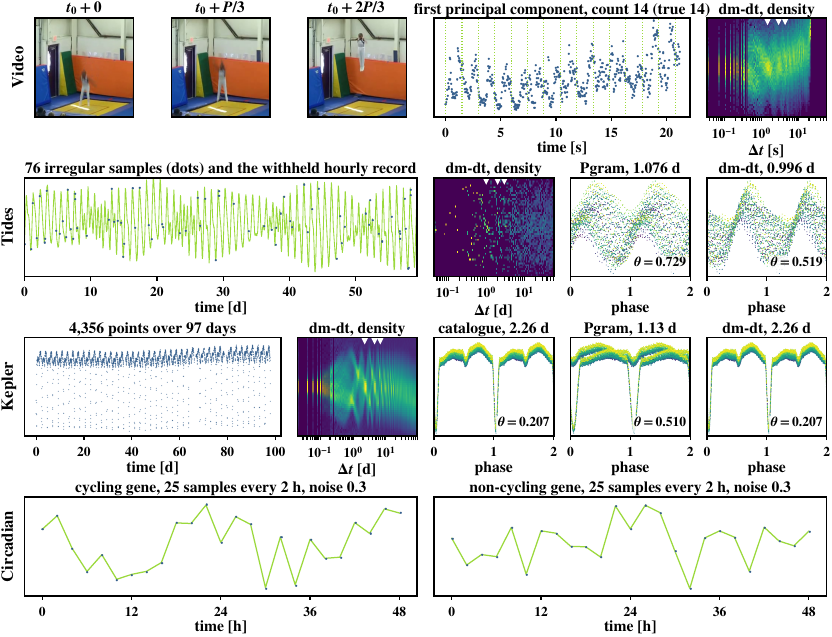}
\caption{The same image and network on other domains (Appendix~\ref{app:other}). Video, three frames one predicted period apart, the first principal component of the frame features with the predicted repetitions, and its dm-dt image. Tides, the irregular samples over the withheld hourly record, folded at each period. Second stellar survey, a recording whose periodogram selects half the eclipsing period. Circadian, a cycling and a non-cycling gene at the setting of Table~\ref{tab:otherseeds}.}
\label{fig:gal_domains}
\end{figure}

Figures~\ref{fig:gal_dmdt}--\ref{fig:gal_domains} show the inputs, attributions, class head, predicted distributions and folds behind Appendices~\ref{app:image}--\ref{app:other}. Every example comes from the headline model with seed 42 and is selected within its class by a fixed rule on held-out data.

\end{document}